\documentclass{article}

\usepackage{PRIMEarxiv}

\usepackage[utf8]{inputenc} 
\usepackage[T1]{fontenc}    
\usepackage{hyperref}       
\usepackage{url}            
\usepackage{booktabs}       
\usepackage{amsfonts}       
\usepackage{nicefrac}       
\usepackage{microtype}      
\usepackage{fancyhdr}       
\usepackage{graphicx}       
\usepackage{xcolor}
\usepackage{makecell}       
\usepackage{caption}
\usepackage{subcaption}     
\usepackage{float}
\graphicspath{{media/}}     

\DeclareUnicodeCharacter{2212}{\ensuremath{-}}      
\DeclareUnicodeCharacter{0394}{\ensuremath{\Delta}} 
\DeclareUnicodeCharacter{03C1}{\ensuremath{\rho}}   
\DeclareUnicodeCharacter{00B1}{\ensuremath{\pm}}    

\newcommand{\pp}{\,pp}
\newcommand{\eqseven}{the angular-distance criterion (Eq.~\ref{eq:argmin})}

\title{Layer duplication and redundancy in Bielik models on Polish benchmarks:\\ 4.5B, 7B and 11B}

\author{
  Jakub Mojsiejuk \\
  AGH University of Krakow \\
  Krakow, Poland \\
  \texttt{} \\
  \And
  Marcin Pietron \\
  AGH University of Krakow \\
  Krakow, Poland \\
  \texttt{} \\
}

\begin{document}
\maketitle

\begin{abstract}
We study how two weight-free depth edits, repeating a block of layers and removing a block of layers, affect three Polish language models of the Bielik family: Bielik-4.5B, Bielik-Minitron-7B and Bielik-11B. Every block of one to four consecutive layers is duplicated in turn, the best blocks are selected on one sample and measured on a disjoint one, and the angular-distance pruning criterion of Gromov et al.\ is applied on top. Sensitivity to depth editing falls as the model grows. Repeating layers 52–54 of Bielik-4.5B raises accuracy on nine zero-shot Polish benchmarks by $+5.63 \pm 0.55$\pp{} ($+2.45 \pm 0.57$\pp{} without CBD, a cyberbullying-detection task that responds unusually strongly), and all three selection samples choose this block. In Bielik-Minitron-7B the best blocks, between layers 22 and 32, add $+1.2$ to $+1.4$\pp{}, about two standard errors. In Bielik-11B the gain stays below 1\pp{}, within noise, and the selection samples disagree on where to duplicate. Pruning shows the mirror image: no layer of the 4.5B or 7B model can be removed without loss, whereas layers 20–23 of Bielik-11B can be removed for $-0.07 \pm 0.53$\pp{} overall ($-1.86 \pm 0.55$\pp{} without CBD). Smaller models benefit from added depth, while the largest one starts to show redundant layers.
\end{abstract}

\keywords{Large language models \and Layer duplication \and Layer pruning \and Gradient-free adaptation}

\section{Introduction}
\label{sec:introduction}

Large language models (LLMs) trade capacity against compute: a deeper or wider model is usually more accurate, but also slower and more expensive to serve. Besides training a new model of a different size, the depth of an existing model can be edited directly. \emph{Layer pruning} removes layers that contribute little and has been studied extensively; several works report that a substantial fraction of the deeper layers of open models can be dropped with modest loss \cite{gromov2024unreasonable,men2024shortgpt}. \emph{Layer duplication}, which runs some layers twice, is far less studied. It is known mostly as a starting point for further training, as in depth up-scaling \cite{kim2023solar} and block expansion \cite{wu2024llamapro}, and from a few probing studies showing that transformers tolerate repeated, skipped or reordered middle layers surprisingly well \cite{sun2024painters,lad2024robustness}. Whether duplication \emph{alone}, with no further training, can improve a model has received little systematic attention.

Duplication without retraining is a form of gradient-free adaptation: the duplicated layers reuse the original weights, so no parameter changes and no gradient is computed. The only cost is extra inference time for the repeated layers. This makes it cheap to search over: a configuration is evaluated, not trained. The same holds for pruning, which makes the two edits natural to study together, as the two directions of a single depth search.

Most results on depth editing come from large English-centric models. It is less clear how they transfer across model scales, or to models built for a single, less-resourced language. We therefore study three models of the Polish Bielik family, Bielik-4.5B \cite{ociepa2025bielikv3small}, Bielik-Minitron-7B \cite{kinas2026minitron} and Bielik-11B \cite{ociepa2025bielik11b}, on nine Polish benchmarks. Our contributions are threefold:
\begin{itemize}
    \item \textbf{Duplication helps the smallest model.} Repeating layers 52–54 of Bielik-4.5B yields $+5.63 \pm 0.55$\pp{} ($+2.45 \pm 0.57$\pp{} without CBD), and all three of our selection samples choose this block.
    \item \textbf{The benefit fades with size.} For Bielik-Minitron-7B the best blocks (between layers 22 and 32) add $+1.2$ to $+1.4$\pp{}, about two standard errors. For Bielik-11B the gain falls below 1\pp{}, within noise, and the selection samples do not agree on where to duplicate.
    \item \textbf{Redundancy appears only at 11B.} Using the angular-distance criterion of Gromov et al.\ \cite{gromov2024unreasonable}, no layer of the 4.5B or 7B model can be removed without a net loss, while layers 20–23 of Bielik-11B can be removed at $-0.07 \pm 0.53$\pp{}. This resilience depends strongly on the CBD benchmark; without it the loss is $-1.86 \pm 0.55$\pp{}.
\end{itemize}

The remainder of this paper is organised as follows. Section~\ref{sec:related_work} reviews related work. Section~\ref{sec:methodology} describes the models, the duplication grid, the selection protocol and the pruning criterion. Section~\ref{sec:results} summarises the results across models, and Sections~\ref{sec:b45}–\ref{sec:b11} report each model in detail. Section~\ref{sec:discussion} discusses the results and their limitations, and Section~\ref{sec:conclusion} concludes.

\section{Related work}
\label{sec:related_work}

\paragraph{Layer pruning.} Gromov et al.\ \cite{gromov2024unreasonable} measure the angular distance between the hidden states entering and leaving a block of consecutive layers and remove the block whose input and output are most similar; after a short healing fine-tune, large models lose little accuracy even when a large fraction of layers is removed. ShortGPT \cite{men2024shortgpt} scores single layers by a related similarity measure (Block Influence) and removes the least influential ones. Minitron \cite{muralidharan2024compact} combines depth and width pruning with knowledge distillation; Bielik-Minitron-7B was produced with this approach \cite{kinas2026minitron}. We use the criterion of Gromov et al.\ without any healing step.

\paragraph{Layer duplication and depth expansion.} Depth up-scaling \cite{kim2023solar} builds a deeper model by stacking two copies of a base model with some layers removed, then continues pre-training; Bielik-11B and Bielik-4.5B were both obtained by depth up-scaling of smaller base models \cite{ociepa2025bielik11b,ociepa2025bielikv3small}. LLaMA Pro \cite{wu2024llamapro} inserts identity-initialised copies of blocks and trains only the new ones. Without any training, Sun et al.\ \cite{sun2024painters} show that middle layers of pretrained transformers can be skipped, reordered or repeated with graceful degradation, and Lad et al.\ \cite{lad2024robustness} find that deleting or swapping adjacent layers retains most of the original accuracy except at the first and last layers. We extend this line of work from probing to selection: we search all blocks of up to four layers, select on held-out data, and test whether the selected duplication actually improves benchmark accuracy.

\section{Method}
\label{sec:methodology}

We edit the depth of a pretrained model in two ways: by running a block of consecutive layers twice (duplication) and by deleting a block (pruning). Neither edit changes any weight. A pruned model is cheaper; a duplicated one costs extra inference compute in proportion to the repeated layers but no extra memory for weights. Because there are hundreds of candidate edits and the benchmarks are small, the main risk is selecting an edit that only looks good by chance. Our protocol therefore separates the sample used to choose an edit from the sample used to report its effect.

\subsection{Models}

We use the instruction-tuned v3.0 releases of three Bielik models, all decoder-only transformers:
\begin{itemize}
\item \textbf{Bielik-4.5B} (Bielik-4.5B-v3.0-Instruct, $n = 60$ layers), built by depth up-scaling a Qwen2.5 model and trained on Polish data \cite{ociepa2025bielikv3small};
\item \textbf{Bielik-Minitron-7B} (Bielik-Minitron-7B-v3.0-Instruct, $n = 40$), obtained from Bielik-11B-v3.0 by structured pruning and knowledge distillation \cite{kinas2026minitron};
\item \textbf{Bielik-11B} (Bielik-11B-v3.0-Instruct, $n = 50$), from the Bielik 11B line obtained by depth up-scaling of Mistral 7B \cite{ociepa2025bielik11b}.
\end{itemize}
Throughout, $n$ denotes the number of transformer layers of the unmodified (baseline) model. Layers are numbered from 0, and a block written as ``52–54'' includes both ends (layers 52, 53 and 54).

\subsection{Duplication grid}

Let $f_0, \dots, f_{n-1}$ be the transformer layers, so that the baseline computes $f_{n-1} \circ \dots \circ f_1 \circ f_0$ on the embedded input. Duplicating the block $B = [i, i+L)$ of $L$ layers starting at layer $i$ gives
\begin{equation}
\label{eq:dup}
f_{n-1} \circ \dots \circ f_{i+L} \circ
\underbrace{\left(f_{i+L-1} \circ \dots \circ f_{i}\right)}_{\mbox{second pass}} \circ
\underbrace{\left(f_{i+L-1} \circ \dots \circ f_{i}\right)}_{\mbox{first pass}} \circ
f_{i-1} \circ \dots \circ f_0 ,
\end{equation}
where both passes use the same weights. The depth becomes $n + L$. We evaluate every block size $L \in \{1, 2, 3, 4\}$ and every start layer $i = 0, \dots, n-1-L$, so the final layer is never duplicated. This gives $\sum_{L=1}^{4} (n-L) = 4n - 10$ configurations: 230 for Bielik-4.5B, 150 for Bielik-Minitron-7B and 190 for Bielik-11B.

\subsection{Selection and measurement samples}

Each configuration is scored on a \emph{selection sample} X, and the chosen configurations are then measured on a disjoint \emph{measurement sample} Y. We use three (X, Y) protocols, identical for the three models (Table~\ref{tab:protocols}). In the two folds f0 and f1, the test set is split into halves A and B; each fold selects on one half and measures on the other. The \emph{train} protocol selects on the train splits of the benchmarks and measures on the full test set.

\begin{table}[H]
\centering
\caption{Selection and measurement samples per protocol.}
\label{tab:protocols}
\begin{tabular}{lll}
\toprule
Protocol & X: selection sample & Y: measurement sample \\
\midrule
f0    & test half B             & test half A (6,327 items) \\
f1    & test half A             & test half B (6,326 items) \\
train & train splits of 7 tasks & full test set (12,653 items) \\
\bottomrule
\end{tabular}
\end{table}

Within X, selection proceeds in three stages. The selection sample is split into three disjoint parts, each stratified by task, i.e.\ each part keeps the proportions of the nine (or seven) tasks found in X, so that no stage is dominated by a single benchmark:
\begin{enumerate}
\item \textbf{Screen} (500 items). All $4n-10$ configurations are scored. The screen results form the heatmaps in Sections~\ref{sec:b45}–\ref{sec:b11}.
\item \textbf{Confirm} (2,000 items). The 10 configurations with the highest screen score are rescored on this larger, independent part. They are re-ranked by their confirm score, and the three best become the candidates dup \#1, dup \#2 and dup \#3, in that order.
\item \textbf{Accept} (the rest of X, about 3,800 items). Each candidate is accepted if its gain over the baseline exceeds one paired standard error (defined below). A candidate that is not accepted is still measured on Y, which lets us check how well the accept test predicts Y.
\end{enumerate}

\subsection{Pruning criterion}

On top of duplication, we apply the layer-pruning criterion of Gromov et al.\ \cite{gromov2024unreasonable}. Let $x^{(\ell)}_t$ be the hidden state entering layer $\ell$ at token $t$. The angular distance between the representations before and after a span of $m$ layers starting at $\ell$ is
\begin{equation}
\label{eq:angular}
d\!\left(x^{(\ell)}, x^{(\ell+m)}\right) = \frac{1}{\pi}\, \frac{1}{T}\sum_{t=1}^{T} \arccos\!\left( \frac{x^{(\ell)}_t \cdot x^{(\ell+m)}_t}{\| x^{(\ell)}_t \|\, \| x^{(\ell+m)}_t \|} \right),
\end{equation}
averaged over the $T$ tokens of a profiling corpus. A span whose output is almost parallel to its input changes the representation little and is a candidate for removal. The span chosen for each length $m$ is
\begin{equation}
\label{eq:argmin}
\ell^{*}(m) = \arg\min_{\ell}\; d\!\left(x^{(\ell)}, x^{(\ell+m)}\right),
\end{equation}
which is Eq.~(7) of \cite{gromov2024unreasonable}. 

We compute the profile once, on the baseline model, using $64$ sequences of $2{,}048$ tokens of Polish C4 \cite{xue2021mt5}. For each span length $m \in \{1, 2, 3\}$ we take the three spans with the smallest distance, giving up to nine candidate cuts. The criterion is applied to the baseline and, separately, to each of the three duplicated candidates dup \#1–3; for a duplicated model, the cut refers to the original layers, and the duplicated block itself is left intact. A cut is kept if the accept-sample loss of the resulting model, relative to the baseline, stays within one paired standard error; accepted cuts may be combined, which is how a single model can lose four or six layers. 
Of the four pruned candidates per protocol (pruned dup \#1–3 and pruned baseline), one, chosen on X, is reported as the \emph{pruned pick}. We apply no healing fine-tune after pruning.

\subsection{Evaluation}

\paragraph{Benchmarks.} We use nine Polish multiple-choice tasks from the Open PL LLM Leaderboard suite \cite{openplllm}, evaluated zero-shot with lm-evaluation-harness 0.4.13 \cite{gao2024harness} and scored by normalised accuracy (\texttt{acc\_norm}). The tasks are: 8TAGS, topic classification of forum posts into eight categories \cite{dadas2020evaluation}; KLEJ-NER, named-entity type classification from the KLEJ benchmark \cite{rybak2020klej}; PSC, recognising whether a summary matches a news article (Polish Summaries Corpus) \cite{rybak2020klej}; DYK, judging whether an answer to a ``Did you know?'' question is correct \cite{rybak2020klej}; CBD, detection of cyberbullying and harmful content in Polish tweets (PolEval 2019, Task 6) \cite{ptaszynski2019cbd}; PPC, paraphrase classification (Polish Paraphrase Corpus); Belebele, multiple-choice reading comprehension \cite{bandarkar2024belebele}; and PolEmo-IN and PolEmo-OUT, sentiment classification of reviews from the training domains and from unseen domains \cite{rybak2020klej}. Belebele has no train split and PolEmo-OUT shares its train split with PolEmo-IN, so the train protocol selects on seven tasks.

\paragraph{CBD.} CBD deserves a separate note because it repeatedly dominates the totals. Its test set is highly imbalanced (81\% of items are \emph{nieszkodliwa}, harmless), yet all three baselines score well below the majority-class rate (0.38, 0.56 and 0.34 accuracy for 4.5B, 7B and 11B). Small changes to the network can therefore move CBD by tens of points. We report every headline number both with and without CBD.

\paragraph{Statistics.} All differences are paired: the edited model and the baseline are scored on the same items. For items $j = 1, \dots, N$ with correctness $c_j \in \{0, 1\}$, the gain is $\Delta = 100 \cdot \overline{(c^{\mbox{edit}}_j - c^{\mbox{base}}_j)}$ in percentage points (pp), and its paired standard error is $100 \cdot s_d / \sqrt{N}$, where $s_d$ is the standard deviation of the per-item differences. Unless stated otherwise, gains are pooled over all items, so larger tasks weigh more; the \emph{task-balanced} gain is the unweighted mean of the nine per-task gains. The \emph{two-fold} estimate pools the measurements of f0 and f1: each of the 12,653 test items is scored once, by the dup \#1 model selected on the other half, so it estimates the gain of the selection procedure rather than of a single fixed model.

\section{Results across models}
\label{sec:results}

Tables~\ref{tab:summary_dup} and~\ref{tab:summary_prune} summarise duplication and pruning for the three models. Three patterns stand out.

First, the gain from duplication shrinks with model size: from $+5.6$\pp{} for 4.5B, to $+1.2$–$1.4$\pp{} for 7B, to below 1\pp{} for 11B. Without CBD the ordering is the same but the gains are smaller ($+2.5$, $+0.5$–$1.2$ and $-0.2$–$+0.8$\pp{}).

Second, the location of the best block becomes less stable with size. All three protocols select block 52–54 in 4.5B, the protocols choose different blocks within one region (layers 22–32) in 7B, and they choose unrelated regions in 11B. The rank correlation between the screen grids of different protocols falls accordingly (Spearman $\rho$ from 0.87–0.90 to 0.35–0.55).

Third, redundancy appears only at the largest scale. The pruning criterion cannot remove any layer of 4.5B or 7B without exceeding the accepted loss, but it removes three to six layers of 11B at no pooled cost.

\begin{table}[H]
\centering
\small
\caption{Duplication summary. Δ vs baseline in pp, measured on Y. The two-fold estimate pools the f0 and f1 measurements (12,653 items, each scored by a model selected without it), taking dup \#1 of each fold.}
\label{tab:summary_dup}
\begin{tabular}{lccc}
\toprule
 & Bielik-4.5B & Bielik-Minitron-7B & Bielik-11B \\
\midrule
Depth $n$ & 60 & 40 & 50 \\
\makecell[l]{Block chosen\\(f0 / f1 / train)} & 52–54 / 52–54 / 52–54 & 29–32 / 22–23 / 24–27 & 27–29 / 9–10 / 26 \\
\makecell[l]{Candidates accepted on X\\(f0 / f1 / train)} & 3 / 3 / 3 & 3 / 0 / 3 & 0 / 3 / 3 \\
Two-fold Δ & +5.64 ± 0.56 & +1.16 ± 0.55 & +0.82 ± 0.52 \\
\quad excl.\ CBD & +2.46 ± 0.57 & +0.52 ± 0.57 & +0.75 ± 0.54 \\
Train-selected Δ & +5.63 ± 0.55 & +1.40 ± 0.55 & +0.78 ± 0.53 \\
\quad excl.\ CBD & +2.45 ± 0.57 & +1.15 ± 0.57 & −0.16 ± 0.55 \\
Grid agreement ρ & 0.87–0.90 & 0.67–0.74 & 0.35–0.55 \\
\bottomrule
\end{tabular}
\end{table}

\begin{table}[H]
\centering
\small
\caption{Pruning summary: the pruned pick obtained with \eqseven, Δ vs baseline in pp, measured on Y.}
\label{tab:summary_prune}
\begin{tabular}{p{3.4cm}p{3.4cm}p{3.4cm}p{3.4cm}}
\toprule
 & \textbf{Bielik-4.5B} & \textbf{Bielik-Minitron-7B} & \textbf{Bielik-11B} \\
\midrule
\makecell[l]{Depth\\(f0 / f1 / train)} & 61 / 62 / 60 & 44 / 41 / 44 & 45 / 47 / 46 \\
\addlinespace
Two-fold Δ & +1.12 ± 0.58 & +1.17 ± 0.55 & −0.02 ± 0.53 \\
\quad excl.\ CBD & −2.48 ± 0.59 & +0.87 ± 0.56 & −1.18 ± 0.54 \\
\addlinespace
Train-selected Δ & +0.45 ± 0.57 & +1.40 ± 0.55 & −0.07 ± 0.53 \\
\quad excl.\ CBD & −2.99 ± 0.59 & +1.15 ± 0.57 & −1.86 ± 0.55 \\
\addlinespace
What was removed & layer 43 (and 30) from a duplicated model & nothing: no cut accepted & layers 20–23 (21–23 in f1; also 40–41 in f0) \\
\bottomrule
\end{tabular}
\end{table}

The grids also share a few structural features. Duplicating the first layer is the worst single change in 7B (−33 to −38\pp{} on screen) and 11B (−36 to −42\pp{}); in 4.5B the worst configuration is block 3–6 (−37 to −41\pp{}). Each of the two larger models also has one middle layer whose duplication collapses accuracy: layer 18 in 7B (−15 to −24\pp{}) and layer 24 in 11B (−19 to −23\pp{}). In 11B, the four layers just before it, 20–23, are the ones the pruning criterion removes at the least cost.

\section{Bielik-4.5B (60 layers)}
\label{sec:b45}

\subsection{Duplication grid, all tasks pooled}
\label{sec:b45_grid}

\begin{figure}[H]
    \centering
    \begin{subfigure}{0.8\textwidth}
        \centering
        \includegraphics[width=\textwidth]{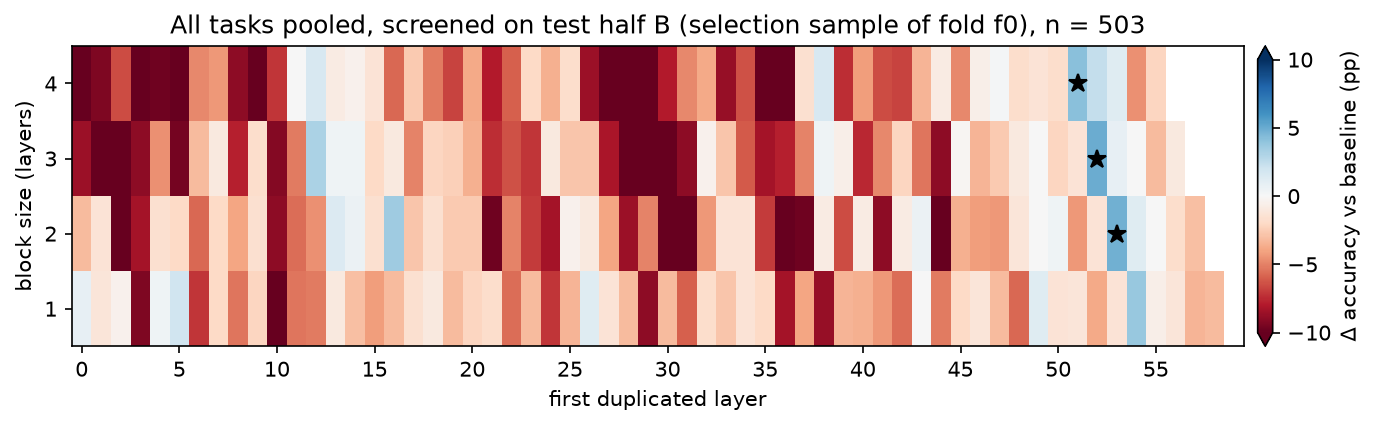}
        \caption{Screened on test half B (fold f0)}
    \end{subfigure}

    \begin{subfigure}{0.8\textwidth}
        \centering
        \includegraphics[width=\textwidth]{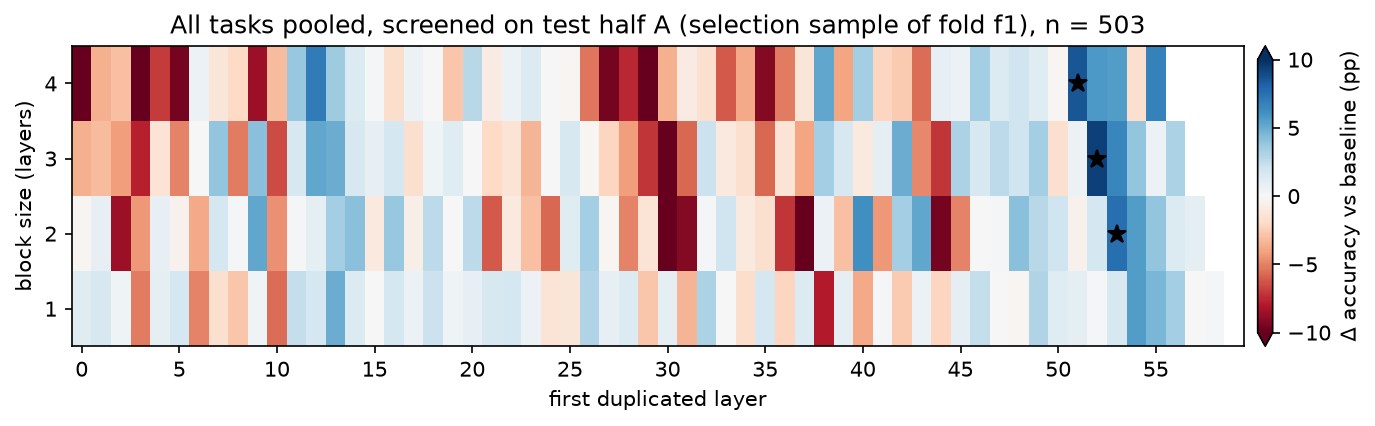}
        \caption{Screened on test half A (fold f1)}
    \end{subfigure}

    \begin{subfigure}{0.8\textwidth}
        \centering
        \includegraphics[width=\textwidth]{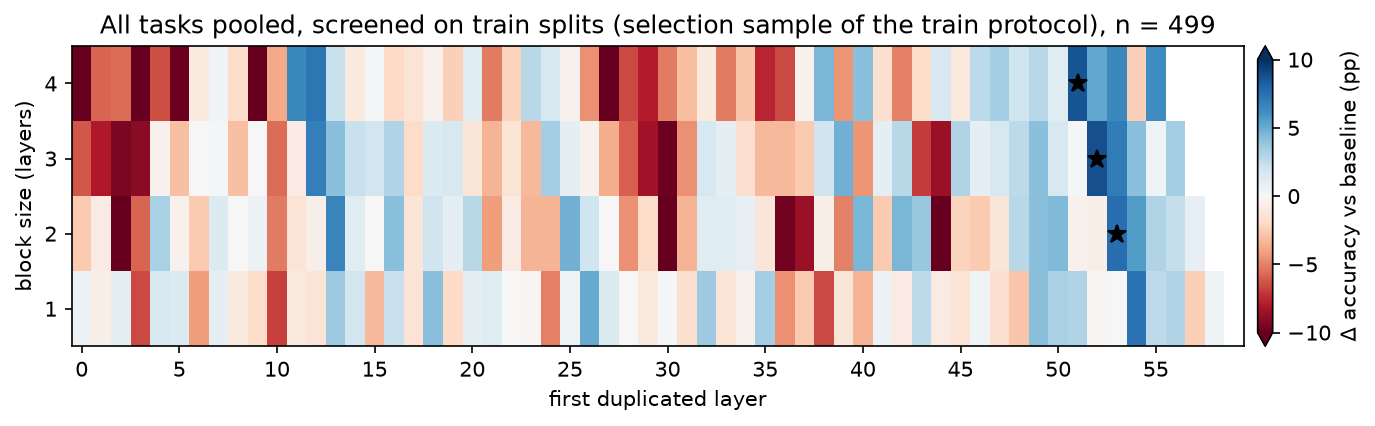}
        \caption{Screened on the train splits}
    \end{subfigure}
    \caption{Bielik-4.5B: all 230 duplications, screen Δ vs baseline (pp).}
    \label{fig:b45_grid}
\end{figure}

Figure~\ref{fig:b45_grid} shows the screen gain of all 230 configurations on each of the three selection samples. Rows are block sizes and columns the first duplicated layer. All heatmaps in this paper, for every model, share one colour scale fixed at ±10\pp{} and clipped beyond it; stars mark the three selected blocks. On all three samples the best block of every size ends at layer 54 (Table~\ref{tab:b45_best}).

\begin{table}[H]
\centering
\caption{Bielik-4.5B: best block per size on each selection sample (screen Δ vs baseline, pp). ``Worst'' is the configuration with the largest loss among all 230; ``configs above baseline'' counts the configurations with a positive screen Δ.}
\label{tab:b45_best}
\begin{tabular}{llll}
\toprule
Block size & f0 screen (test half B) & f1 screen (test half A) & train screen \\
\midrule
1 & layer 54: +3.8 & layer 54: +5.6 & layer 54: +7.4 \\
2 & 53–54: +4.8 & 53–54: +7.6 & 53–54: +7.6 \\
3 & 52–54: +5.0 & 52–54: +9.3 & 52–54: +8.8 \\
4 & 51–54: +4.2 & 51–54: +8.5 & 51–54: +8.6 \\
worst (any size) & 3–6: −40.4 & 3–6: −36.8 & 3–6: −41.1 \\
configs above baseline & 25 / 230 & 118 / 230 & 100 / 230 \\
\bottomrule
\end{tabular}
\end{table}

The three grids rank the 230 configurations alike: Spearman ρ = 0.87 (f0 vs f1), 0.90 (f0 vs train) and 0.89 (f1 vs train), and each pair shares 6 of its top 10. The f0 grid sits lower overall, with only 25 configurations above baseline against 118 and 100. This is a property of the screen sample rather than of the configurations: the baseline scores higher on f0's screen sample (0.662, against 0.632 for f1 and 0.653 for train), so there is less headroom and part of the baseline's advantage on those 500 items is luck that an edited model does not share. The same effect, in the opposite direction, makes the f1 grid look most favourable in every model (Section~\ref{sec:discussion}).

\subsection{Duplication grid per evaluation dataset}

\begin{figure}[H]
    \centering
    \begin{subfigure}{0.49\textwidth}\centering\includegraphics[width=\textwidth]{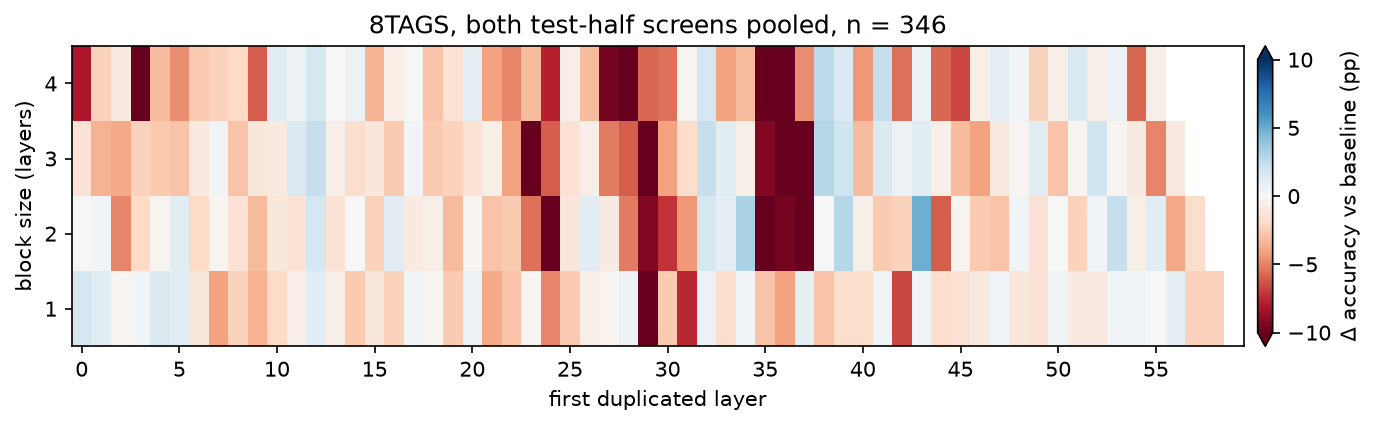}\caption{8TAGS ($n_{\mbox{screen}}=346$)}\end{subfigure}\hfill
    \begin{subfigure}{0.49\textwidth}\centering\includegraphics[width=\textwidth]{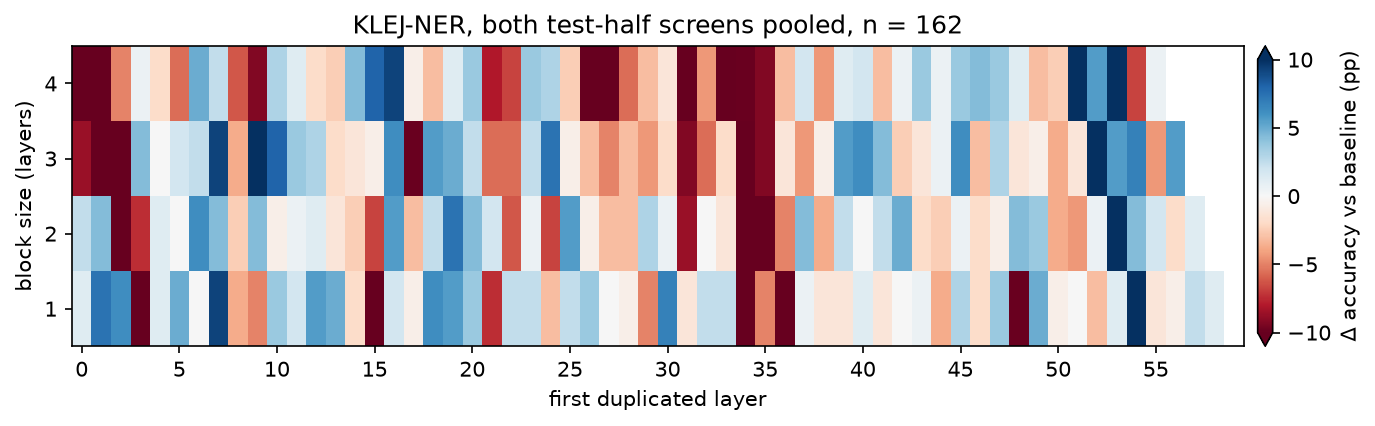}\caption{KLEJ-NER ($n_{\mbox{screen}}=162$)}\end{subfigure}

    \begin{subfigure}{0.49\textwidth}\centering\includegraphics[width=\textwidth]{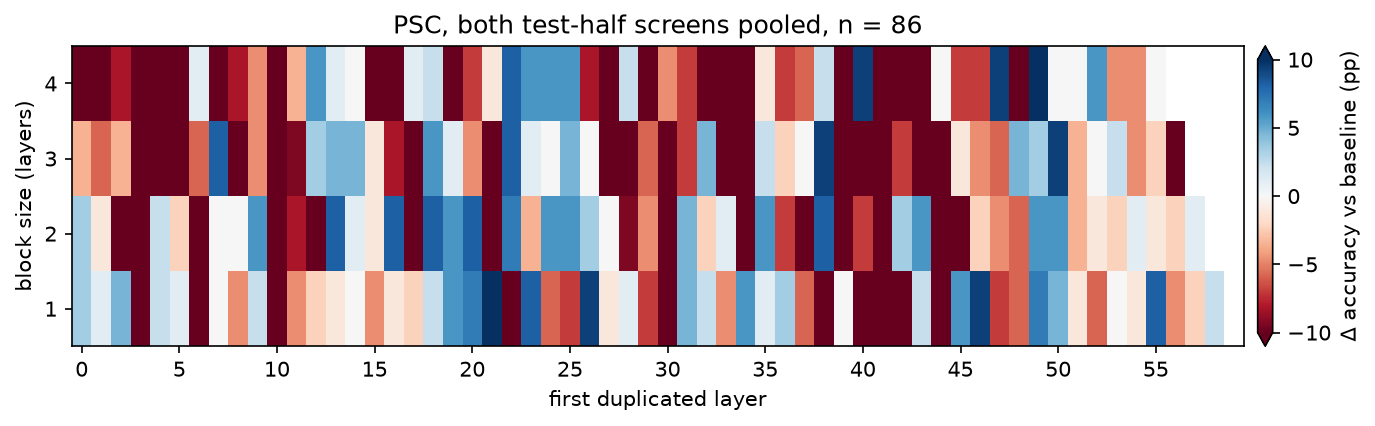}\caption{PSC ($n_{\mbox{screen}}=86$)}\end{subfigure}\hfill
    \begin{subfigure}{0.49\textwidth}\centering\includegraphics[width=\textwidth]{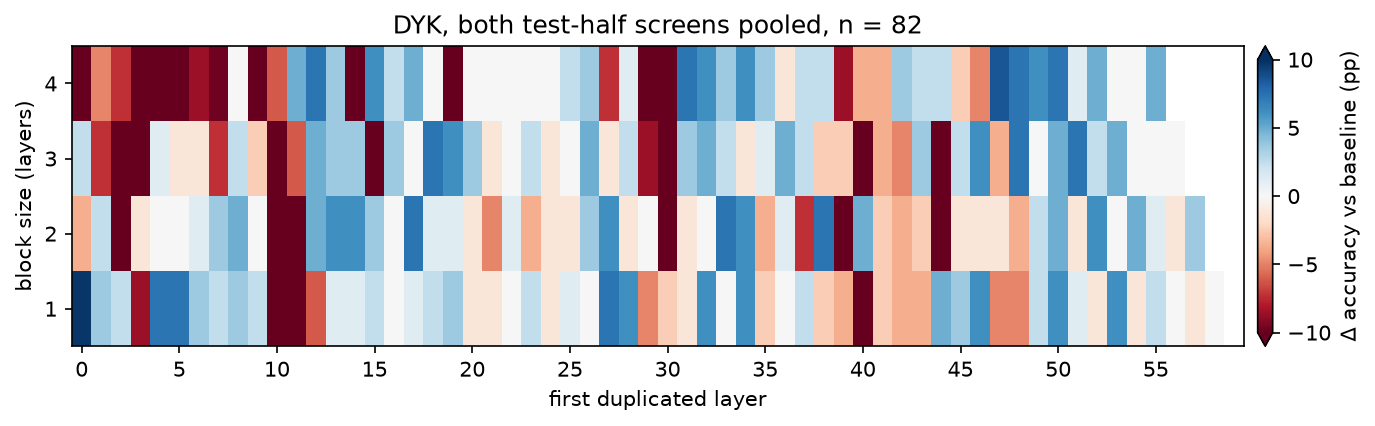}\caption{DYK ($n_{\mbox{screen}}=82$)}\end{subfigure}

    \begin{subfigure}{0.49\textwidth}\centering\includegraphics[width=\textwidth]{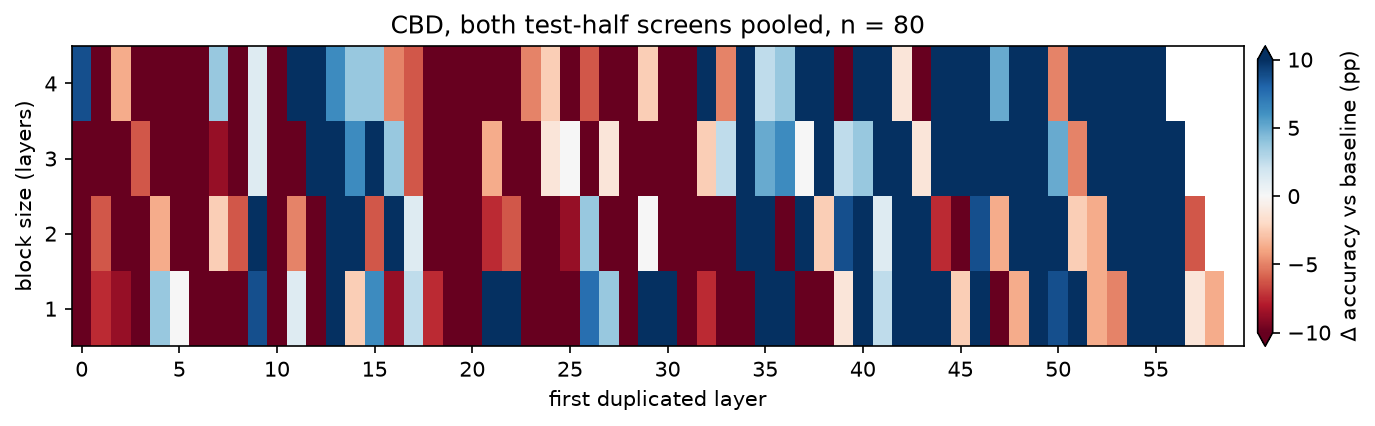}\caption{CBD ($n_{\mbox{screen}}=80$)}\end{subfigure}\hfill
    \begin{subfigure}{0.49\textwidth}\centering\includegraphics[width=\textwidth]{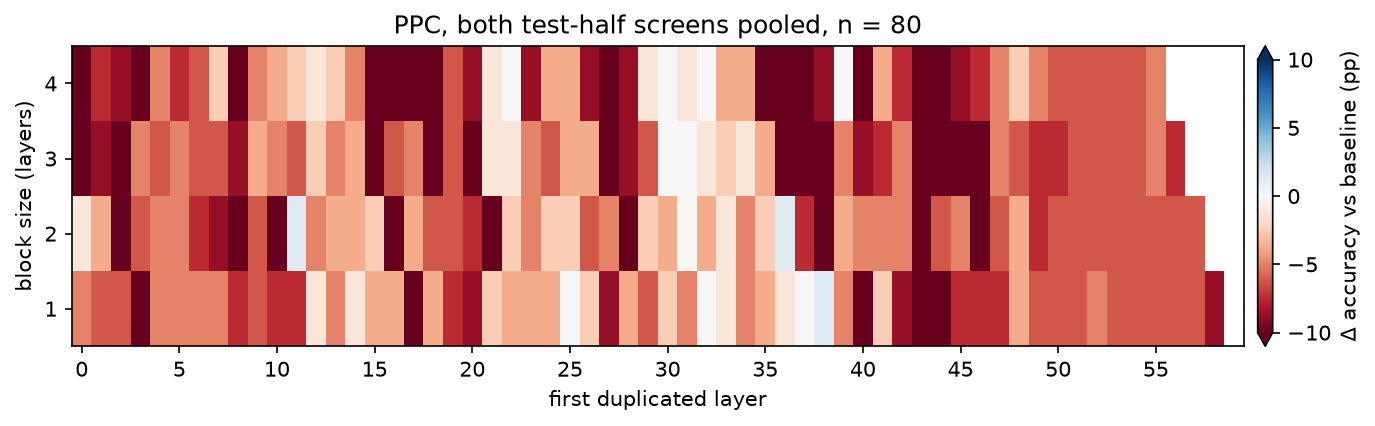}\caption{PPC ($n_{\mbox{screen}}=80$)}\end{subfigure}

    \begin{subfigure}{0.49\textwidth}\centering\includegraphics[width=\textwidth]{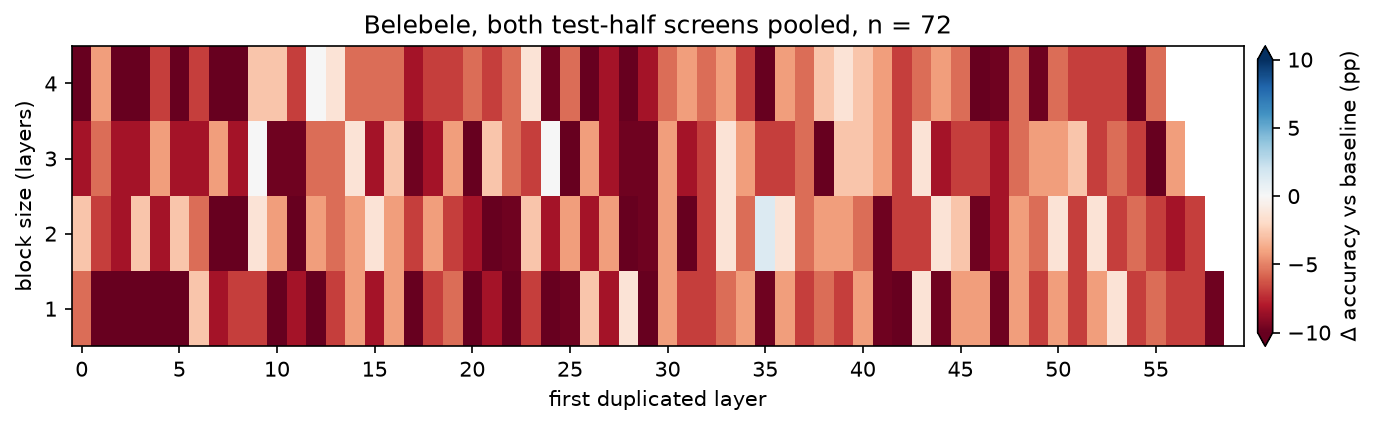}\caption{Belebele ($n_{\mbox{screen}}=72$)}\end{subfigure}\hfill
    \begin{subfigure}{0.49\textwidth}\centering\includegraphics[width=\textwidth]{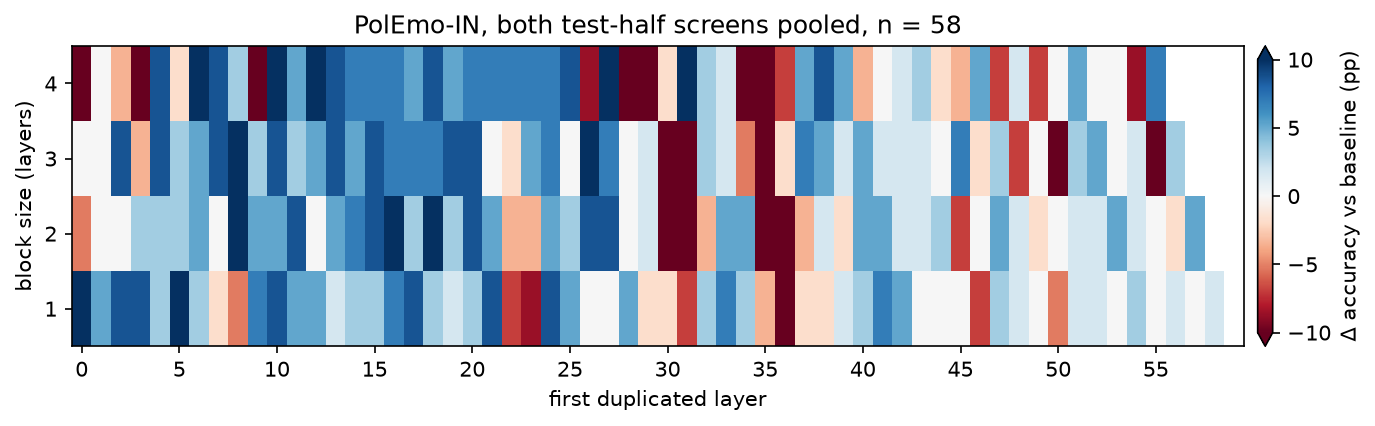}\caption{PolEmo-IN ($n_{\mbox{screen}}=58$)}\end{subfigure}

    \begin{subfigure}{0.49\textwidth}\centering\includegraphics[width=\textwidth]{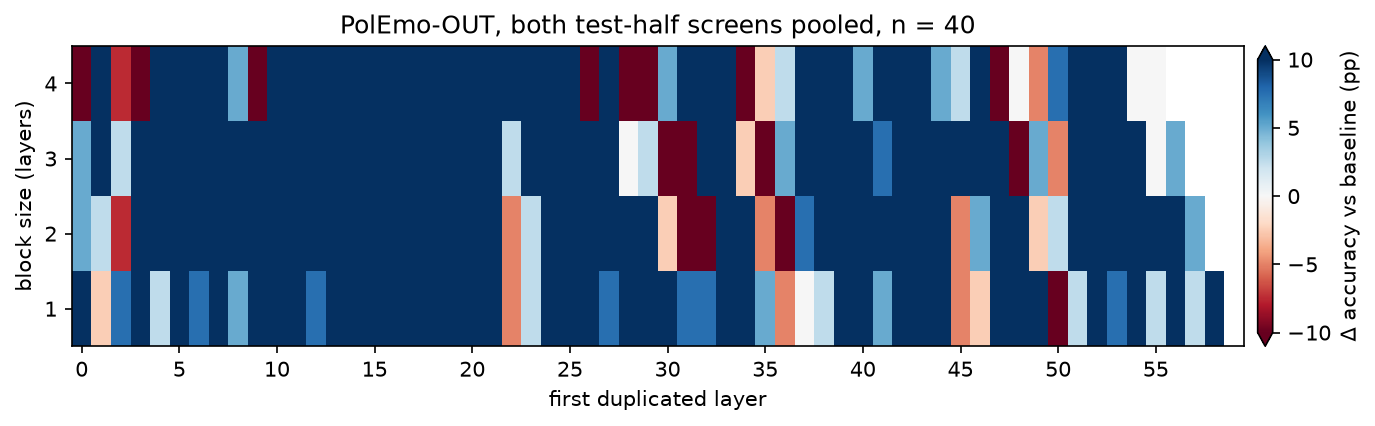}\caption{PolEmo-OUT ($n_{\mbox{screen}}=40$)}\end{subfigure}
    \caption{Bielik-4.5B: duplication grid per task, pooled test-half screens (1,000 items). $n_{\mbox{screen}}$ is the number of screen items of the task. Same colour scale as Figure~\ref{fig:b45_grid}.}
    \label{fig:b45_tasks}
\end{figure}

Figure~\ref{fig:b45_tasks} splits the pooled test-half screens (1,000 items) by task. The late block 52–54 helps the tasks on which the baseline is weak (KLEJ-NER, CBD, PolEmo) and leaves the strong ones (DYK, PSC, 8TAGS) roughly unchanged. PPC and Belebele have almost no block that helps: only 3 and 1 of the 230 configurations score above baseline on them. The smaller tasks have 40–90 screen items each, so individual cells are noisy.

\begin{table}[H]
\centering
\caption{Bielik-4.5B per task. The screen columns use the pooled test-half screens; the last two columns are measured on the full test set (Y of the train protocol) for the selected model (52–54 duplicated) and its pruned pick.}
\label{tab:b45_tasks}
\resizebox{\textwidth}{!}{%
\begin{tabular}{lccccccc}
\toprule
\textbf{Task} & \makecell{\textbf{Screen}\\$\mathbf{n}$} & \makecell{\textbf{Baseline}\\\textbf{acc.}} & \makecell{\textbf{Best block on}\\\textbf{screen (Δ)}} & \makecell{\textbf{52–54 on}\\\textbf{screen Δ}} & \makecell{\textbf{Configs above}\\\textbf{baseline}} & \makecell{\textbf{52–54 measured}\\\textbf{Δ (Y)}} & \makecell{\textbf{Pruned pick}\\\textbf{measured Δ (Y)}} \\
\midrule
8TAGS      & 346 & 0.716 & 43–44 (+4.9)  & +2.0  & 60 / 230  & +0.6 ± 1.0  & −2.5 ± 1.0 \\
KLEJ-NER   & 162 & 0.395 & 52–54 (+17.9) & +17.9 & 110 / 230 & +9.2 ± 1.5  & +4.2 ± 1.5 \\
PSC        & 86  & 0.881 & 21 (+10.5)    & 0.0   & 79 / 230  & −1.5 ± 1.4  & −18.6 ± 1.7 \\
DYK        & 82  & 0.859 & 0 (+9.8)      & +2.4  & 108 / 230 & −0.5 ± 1.5  & −2.9 ± 1.5 \\
CBD        & 80  & 0.381 & 53–54 (+42.5) & +41.2 & 102 / 230 & +42.6 ± 1.9 & +40.5 ± 2.0 \\
PPC        & 80  & 0.755 & 38 (+1.2)     & −6.2  & 3 / 230   & +0.2 ± 1.9  & −0.6 ± 1.9 \\
Belebele   & 72  & 0.800 & 35–36 (+1.4)  & −6.9  & 1 / 230   & −0.2 ± 1.8  & −14.9 ± 2.1 \\
PolEmo-IN  & 58  & 0.640 & 0 (+15.5)     & +5.2  & 145 / 230 & +4.0 ± 2.6  & +3.2 ± 2.6 \\
PolEmo-OUT & 40  & 0.506 & 16 (+20.0)    & +20.0 & 192 / 230 & +12.6 ± 3.0 & +4.7 ± 3.1 \\
\bottomrule
\end{tabular}}
\end{table}

Table~\ref{tab:b45_tasks} gives the numbers. On the small tasks, a task-specific best block (PSC layer 21, DYK layer 0, PolEmo-IN layer 0) is mostly screen noise: with 40–90 items, one standard error of a screen gain is 4–7\pp{}, so a gain of 10\pp{} on one task is only about two standard errors, and with 230 configurations several such outliers are expected by chance. The measured column is more reliable because it uses the whole test set (on the order of a thousand items or more per task) and a model that was selected without seeing those items. It confirms large gains on CBD (+42.6\pp{}), PolEmo-OUT (+12.6\pp{}), KLEJ-NER (+9.2\pp{}) and PolEmo-IN (+4.0\pp{}), and shows no task with a significant loss; on the five remaining tasks the change is within about one standard error of zero.

\subsection{Selected blocks: X versus Y}

All three protocols select the same three blocks (52–54, 53–54 and 51–54), all nine candidates pass the accept test on X, and all improve on Y (Table~\ref{tab:b45_sel}).

\begin{table}[H]
\centering
\caption{Bielik-4.5B: selected duplicated models. Confirm and accept are on X, measure on Y; Δ vs baseline in pp.}
\label{tab:b45_sel}
\resizebox{\textwidth}{!}{%
\begin{tabular}{lccccccc}
\toprule
Protocol & Rank & Block & Depth & Confirm Δ (X) & Accept Δ (X) & Measure Δ (Y) & Measure Δ excl.\ CBD (Y) \\
\midrule
f0    & 1 & 52–54 & 63 & +6.65 & +3.45 ± 1.00 & +6.67 ± 0.79 & +3.28 ± 0.81 \\
f0    & 2 & 53–54 & 62 & +6.45 & +2.54 ± 1.01 & +5.78 ± 0.79 & +2.30 ± 0.81 \\
f0    & 3 & 51–54 & 64 & +6.25 & +3.40 ± 1.01 & +6.39 ± 0.79 & +3.02 ± 0.81 \\
\midrule
f1    & 1 & 52–54 & 63 & +5.45 & +6.95 ± 1.01 & +4.60 ± 0.79 & +1.65 ± 0.81 \\
f1    & 2 & 51–54 & 64 & +5.30 & +6.67 ± 1.01 & +4.36 ± 0.79 & +1.49 ± 0.81 \\
f1    & 3 & 53–54 & 62 & +4.45 & +6.25 ± 1.01 & +3.95 ± 0.79 & +0.89 ± 0.82 \\
\midrule
train & 1 & 52–54 & 63 & +5.75 & +6.18 ± 1.00 & +5.63 ± 0.55 & +2.45 ± 0.57 \\
train & 2 & 51–54 & 64 & +5.65 & +5.37 ± 1.00 & +5.37 ± 0.56 & +2.26 ± 0.57 \\
train & 3 & 53–54 & 62 & +5.30 & +5.18 ± 1.01 & +4.87 ± 0.56 & +1.60 ± 0.57 \\
\midrule
f0 + f1 pooled & 1 & 52–54 & 63 & & & +5.64 ± 0.56 & +2.46 ± 0.57 \\
\bottomrule
\end{tabular}}
\end{table}

The pooled row combines the f0 and f1 measurements, so all 12,653 test items are scored once, each by a model selected without them; its task-balanced gain is +7.47\pp{} (+3.08\pp{} without CBD). The task-balanced gain is larger than the item-pooled one because the tasks that gain most (CBD, PolEmo) are small and weigh less when items are pooled. To check whether the accept test on X predicts the outcome on Y, we compare signs for every distinct edited model in Tables~\ref{tab:b45_sel} and~\ref{tab:b45_prune} (18 models after removing duplicates and unpruned copies). The sign of the accept-sample gain matched the sign of the measured gain in 15 of the 18, so for this model the accept test is a good predictor of the outcome on unseen items.

\subsection{Pruning on top}

The pruning criterion cannot remove a layer from this model without loss. No cut of the baseline passed the accept test in any protocol. Removing layer 43 alone, the single layer with the smallest angular distance (Eq.~\ref{eq:argmin}), cost 5.6\pp{} on f0's accept sample. Longer spans (two and three layers) were also evaluated, and none was accepted on any model. On the duplicated models, the accepted cuts were single layers: layer 43, or layers 30 and 43 in two train-protocol cases. In every case the duplicated block was left intact. Table~\ref{tab:b45_prune} lists the resulting models.

\begin{table}[H]
\centering
\caption{Bielik-4.5B: pruned models, Δ vs baseline in pp, measured on Y.}
\label{tab:b45_prune}
\resizebox{\textwidth}{!}{%
\begin{tabular}{lcccccc}
\toprule
 & \makecell{dup \#1,\\not pruned} & \makecell{pruned\\dup \#1} & \makecell{pruned\\dup \#2} & \makecell{pruned\\dup \#3} & \makecell{pruned\\baseline} & \textbf{pruned pick} \\
\midrule
Depth (f0 / f1 / train) & 63 / 63 / 63 & 62 / 62 / 61 & 61 / 63 / 63 & 63 / 61 / 60 & 60 / 60 / 60 & 61 / 62 / 60 \\
\addlinespace
f0 + f1 pooled Δ & +5.64 ± 0.56 & +1.27 ± 0.58 & +1.11 ± 0.58 & +1.32 ± 0.58 & no cut accepted & +1.12 ± 0.58 \\
\quad excl.\ CBD & +2.46 ± 0.57 & −2.31 ± 0.59 & −2.47 ± 0.59 & −2.26 ± 0.59 & & −2.48 ± 0.59 \\
\addlinespace
train-selected Δ & +5.63 ± 0.55 & −0.21 ± 0.57 & +0.97 ± 0.57 & +0.45 ± 0.57 & no cut accepted & +0.45 ± 0.57 \\
\quad excl.\ CBD & +2.45 ± 0.57 & −3.53 ± 0.59 & −2.60 ± 0.59 & −2.99 ± 0.59 & & −2.99 ± 0.59 \\
\bottomrule
\end{tabular}}
\end{table}

Pruning removes most of what duplication gained. Without CBD, every pruned model is 2.3–3.5\pp{} \emph{below} the baseline, while the duplicated model it started from was 2.5\pp{} above it. Table~\ref{tab:b45_tasks} shows where the loss goes. The pruned pick keeps the gains on CBD (+40.5\pp{}) and, in part, on KLEJ-NER (+4.2\pp{}) and PolEmo (+3.2 and +4.7\pp{}), but loses heavily on PSC (−18.6\pp{}) and Belebele (−14.9\pp{}), two tasks on which the baseline is strong (0.88 and 0.80) and which require relating a long passage to a short text (a summary, or a question and answer). Smaller losses appear on DYK (−2.9\pp{}) and 8TAGS (−2.5\pp{}). In other words, the accept test was passed mainly because the CBD gain inherited from duplication hid real losses on other tasks. This is why the excl.-CBD columns are the more informative ones for pruning.

\section{Bielik-Minitron-7B (40 layers)}
\label{sec:b7}

\subsection{Duplication grid, all tasks pooled}

\begin{figure}[H]
    \centering
    \begin{subfigure}{0.8\textwidth}
        \centering
        \includegraphics[width=\textwidth]{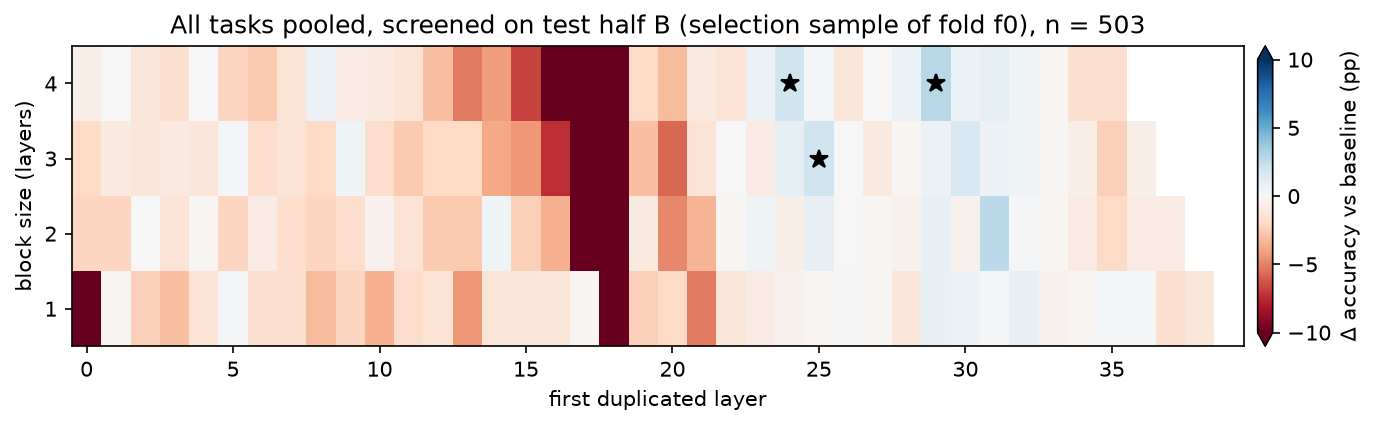}
        \caption{Screened on test half B (fold f0)}
    \end{subfigure}

    \begin{subfigure}{0.8\textwidth}
        \centering
        \includegraphics[width=\textwidth]{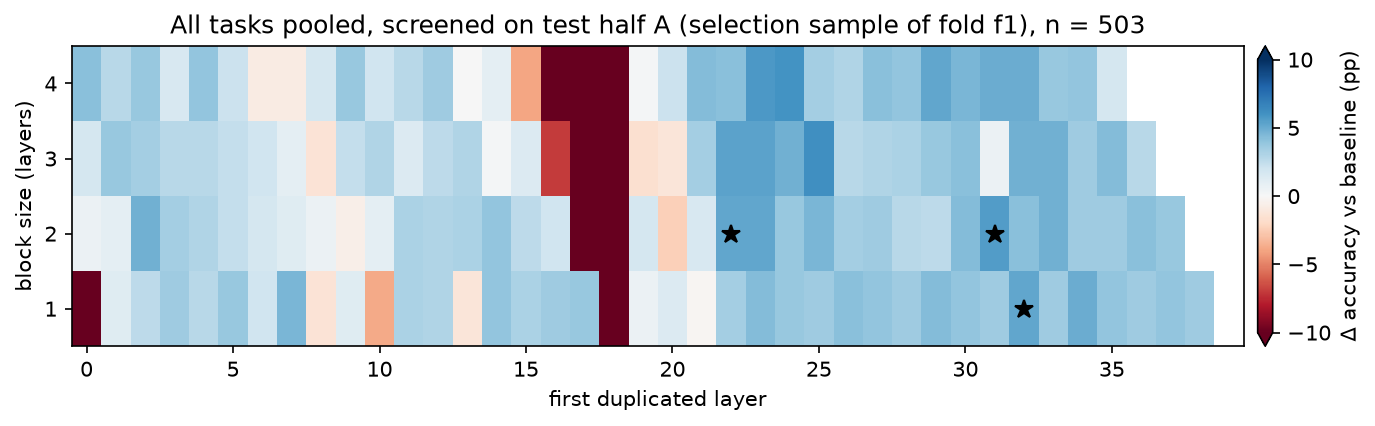}
        \caption{Screened on test half A (fold f1)}
    \end{subfigure}

    \begin{subfigure}{0.8\textwidth}
        \centering
        \includegraphics[width=\textwidth]{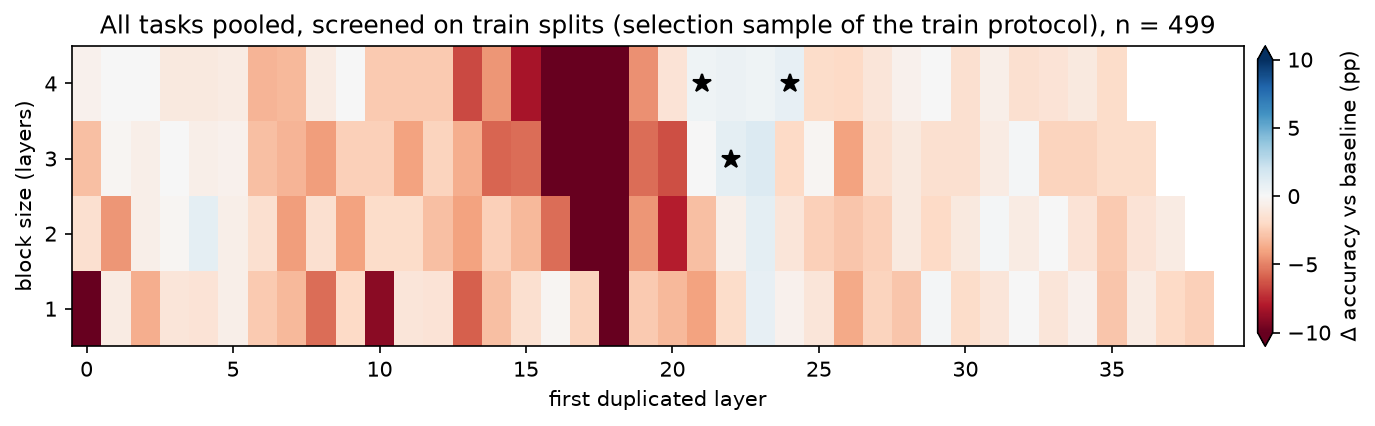}
        \caption{Screened on the train splits}
    \end{subfigure}
    \caption{Bielik-Minitron-7B: all 150 duplications, screen Δ vs baseline (pp).}
    \label{fig:b7_grid}
\end{figure}

Figure~\ref{fig:b7_grid} shows the 150 configurations of Bielik-Minitron-7B, with the same scale and layout as Figure~\ref{fig:b45_grid}. The useful region is layers 22–32, but its peak moves with the selection sample (Table~\ref{tab:b7_best}): f0 and f1 favour blocks ending at layer 32, while the train sample favours blocks around layers 23–27. Outside this region, duplication mostly hurts. Every block containing layer 18 loses accuracy (−15 to −24\pp{} for layer 18 alone), and duplicating layer 0 is the most damaging change (−33 to −38\pp{}). Unlike in 4.5B, the best screen gains are small on two of the three samples (at most +2.8\pp{} on f0 and +1.4\pp{} on train); only the f1 sample shows gains of 5–6\pp{}.

\begin{table}[H]
\centering
\caption{Bielik-Minitron-7B: best block per size on each selection sample (screen Δ vs baseline, pp).}
\label{tab:b7_best}
\begin{tabular}{llll}
\toprule
Block size & f0 screen (test half B) & f1 screen (test half A) & train screen \\
\midrule
1 & layer 29: +0.8 & layer 32: +5.2 & layer 23: +0.8 \\
2 & 31–32: +2.6 & 31–32: +5.6 & 4–5: +1.0 \\
3 & 25–27: +2.0 & 25–27: +6.2 & 23–25: +1.4 \\
4 & 29–32: +2.8 & 24–27: +6.0 & 24–27: +0.8 \\
worst (any size) & layer 0: −38.4 & layer 0: −33.0 & layer 0: −34.5 \\
configs above baseline & 31 / 150 & 127 / 150 & 12 / 150 \\
\bottomrule
\end{tabular}
\end{table}

The grids agree less than those of 4.5B: Spearman ρ = 0.74 (f0 vs f1), 0.67 (f0 vs train) and 0.70 (f1 vs train), with 5, 2 and 5 of the top 10 shared. The correlation is still fairly high because all three grids share the same large losses (layer 0, layer 18 and the early layers), which dominate a rank correlation. Among the configurations near zero, which include all the candidates worth selecting, the ordering is much less consistent. As for 4.5B, the f1 grid sits highest: its baseline screen score is the lowest of the three (0.672, against 0.710 and 0.707), and 127 of 150 configurations score above it, against 31 and 12 on the other samples. Many of the f1 gains therefore reflect a weak baseline on that sample rather than a better model.

\subsection{Duplication grid per evaluation dataset}

\begin{figure}[H]
    \centering
    \begin{subfigure}{0.49\textwidth}\centering\includegraphics[width=\textwidth]{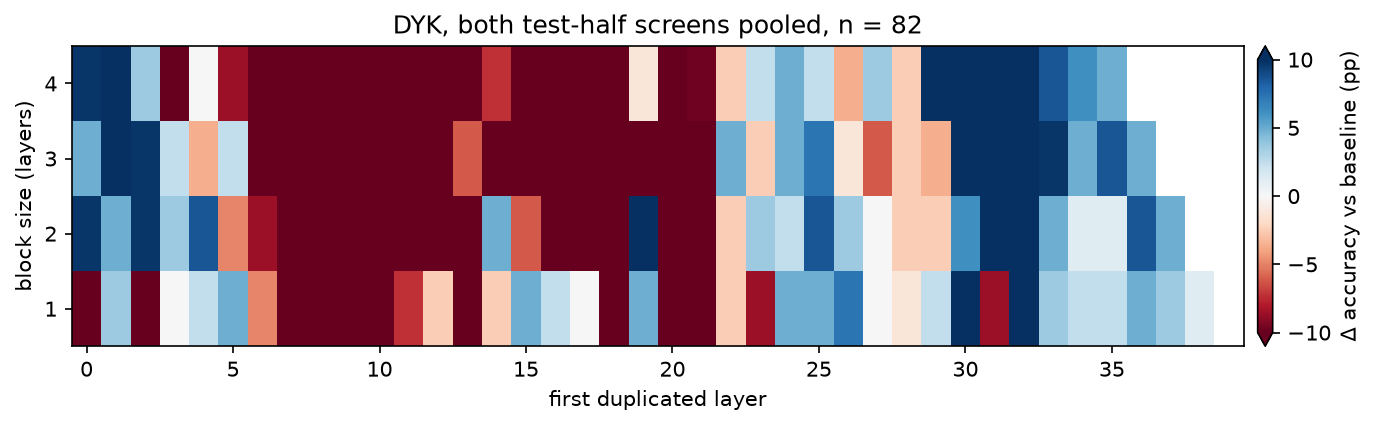}\caption{8TAGS ($n_{\mbox{screen}}=346$)}\end{subfigure}\hfill
    \begin{subfigure}{0.49\textwidth}\centering\includegraphics[width=\textwidth]{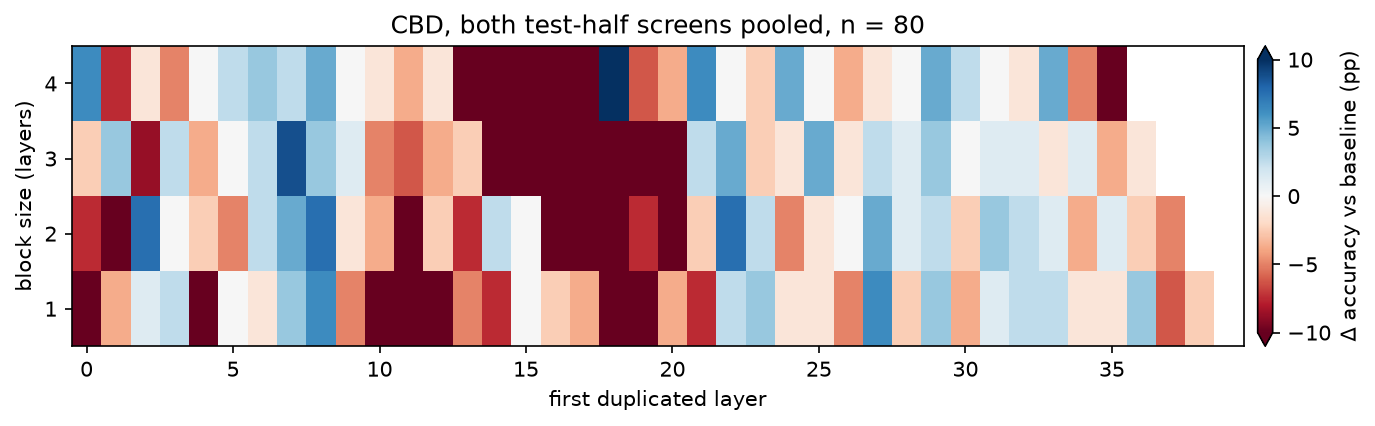}\caption{KLEJ-NER ($n_{\mbox{screen}}=162$)}\end{subfigure}

    \begin{subfigure}{0.49\textwidth}\centering\includegraphics[width=\textwidth]{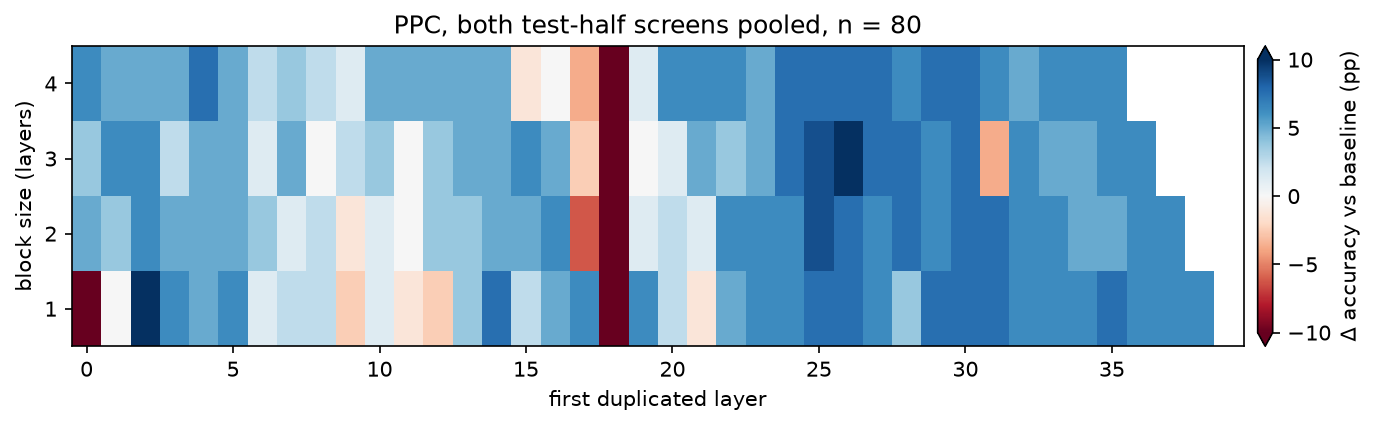}\caption{PSC ($n_{\mbox{screen}}=86$)}\end{subfigure}\hfill
    \begin{subfigure}{0.49\textwidth}\centering\includegraphics[width=\textwidth]{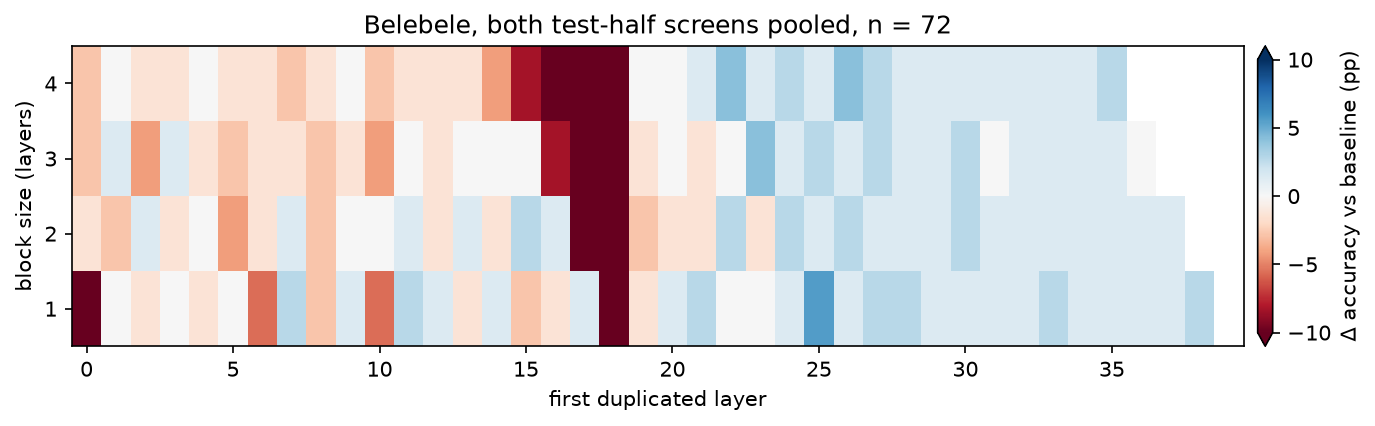}\caption{DYK ($n_{\mbox{screen}}=82$)}\end{subfigure}

    \begin{subfigure}{0.49\textwidth}\centering\includegraphics[width=\textwidth]{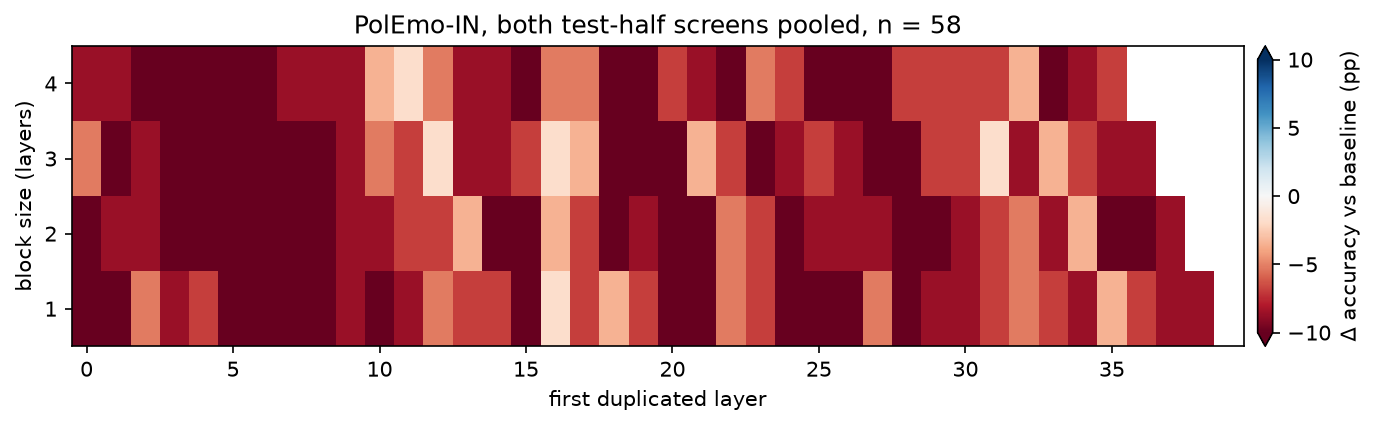}\caption{CBD ($n_{\mbox{screen}}=80$)}\end{subfigure}\hfill
    \begin{subfigure}{0.49\textwidth}\centering\includegraphics[width=\textwidth]{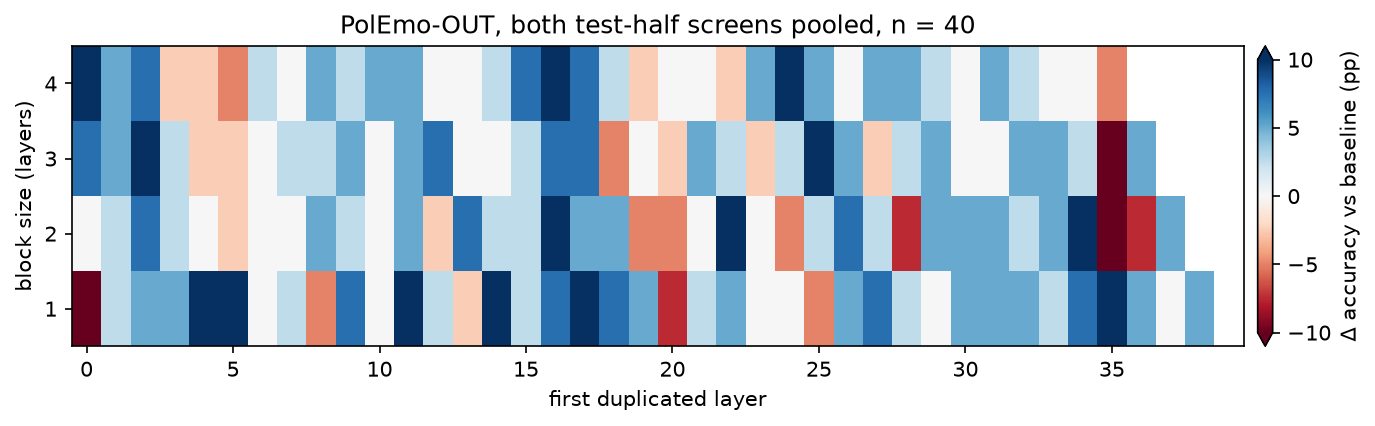}\caption{PPC ($n_{\mbox{screen}}=80$)}\end{subfigure}

    \begin{subfigure}{0.49\textwidth}\centering\includegraphics[width=\textwidth]{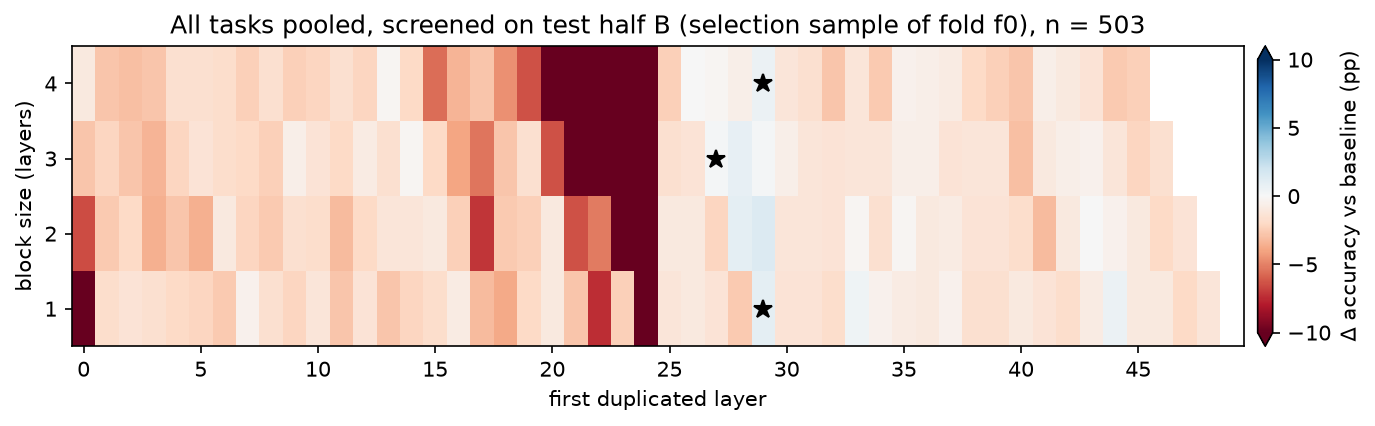}\caption{Belebele ($n_{\mbox{screen}}=72$)}\end{subfigure}\hfill
    \begin{subfigure}{0.49\textwidth}\centering\includegraphics[width=\textwidth]{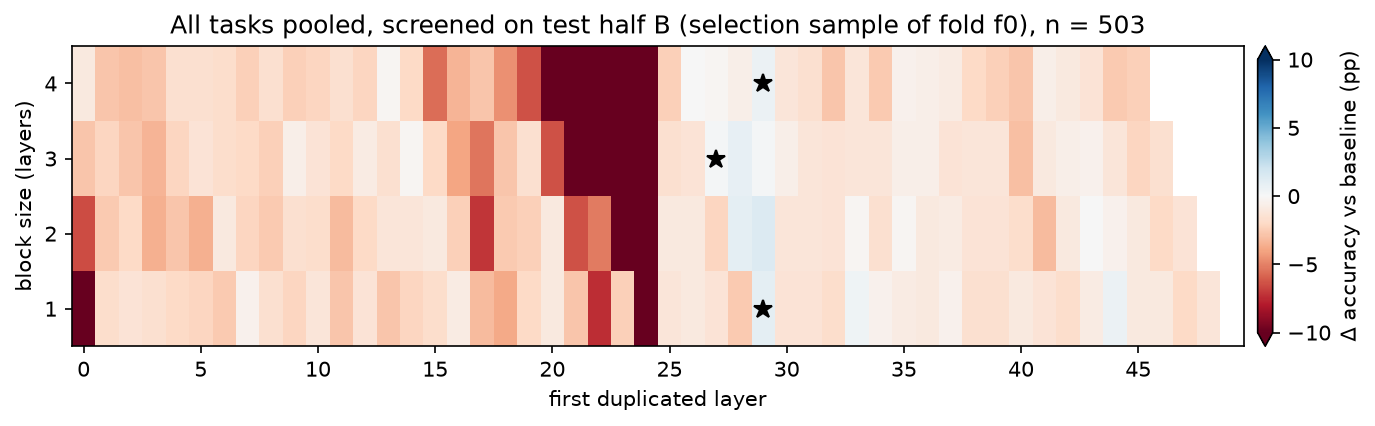}\caption{PolEmo-IN ($n_{\mbox{screen}}=58$)}\end{subfigure}

    \begin{subfigure}{0.49\textwidth}\centering\includegraphics[width=\textwidth]{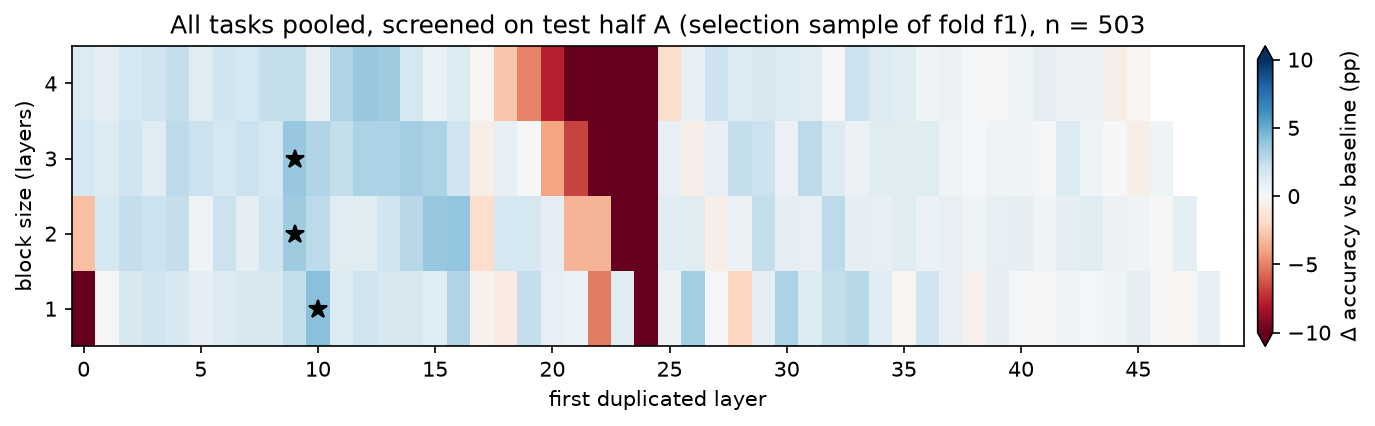}\caption{PolEmo-OUT ($n_{\mbox{screen}}=40$)}\end{subfigure}
    \caption{Bielik-Minitron-7B: duplication grid per task, pooled test-half screens (1,000 items). Same colour scale as Figure~\ref{fig:b45_grid}.}
    \label{fig:b7_tasks}
\end{figure}

The block selected by the train protocol, 24–27, gains on five tasks when measured on the full test set (KLEJ-NER, PSC, DYK, CBD and PolEmo-OUT, +3.0 to +4.8\pp{}) and loses on none beyond noise (Table~\ref{tab:b7_tasks}, Figure~\ref{fig:b7_tasks}). CBD does not dominate here as it does in 4.5B; the baseline is already better on it (0.562). Two tasks resist duplication almost completely: on 8TAGS only 2 of the 150 configurations score above baseline, and on PolEmo-IN none does. Both are tasks on which the baseline is already strong (0.763 and 0.828).

\begin{table}[H]
\centering
\caption{Bielik-Minitron-7B per task. The measured column is the train-selected model (24–27 duplicated) on the full test set. The pruning criterion accepted no cut on it, so the pruned pick is the same model.}
\label{tab:b7_tasks}
\resizebox{\textwidth}{!}{%
\begin{tabular}{lcccccc}
\toprule
\textbf{Task} & \makecell{\textbf{Screen}\\$\mathbf{n}$} & \makecell{\textbf{Baseline}\\\textbf{acc.}} & \makecell{\textbf{Best block on}\\\textbf{screen (Δ)}} & \makecell{\textbf{24–27 on}\\\textbf{screen Δ}} & \makecell{\textbf{Configs above}\\\textbf{baseline}} & \makecell{\textbf{24–27 measured}\\\textbf{Δ (Y)}} \\
\midrule
8TAGS      & 346 & 0.763 & 14–15 (+0.6)  & −0.3  & 2 / 150   & −0.4 ± 0.9 \\
KLEJ-NER   & 162 & 0.426 & 12 (+13.6)    & +7.4  & 121 / 150 & +3.7 ± 1.6 \\
PSC        & 86  & 0.709 & 11–12 (+26.7) & +14.0 & 141 / 150 & +3.0 ± 1.9 \\
DYK        & 82  & 0.671 & 32–35 (+15.9) & +4.9  & 66 / 150  & +4.8 ± 2.0 \\
CBD        & 80  & 0.562 & 18–21 (+15.0) & +5.0  & 52 / 150  & +4.3 ± 2.1 \\
PPC        & 80  & 0.750 & 2 (+10.0)     & +7.5  & 129 / 150 & −1.1 ± 1.8 \\
Belebele   & 72  & 0.861 & 25 (+5.6)     & +2.8  & 73 / 150  & +0.1 ± 1.6 \\
PolEmo-IN  & 58  & 0.828 & 16 (−1.7)     & −6.9  & 0 / 150   & −1.2 ± 2.2 \\
PolEmo-OUT & 40  & 0.775 & 16–19 (+15.0) & +12.5 & 95 / 150  & +3.0 ± 2.5 \\
\bottomrule
\end{tabular}}
\end{table}

\subsection{Selected blocks: X versus Y}

The protocols choose different blocks (Table~\ref{tab:b7_sel}). The f0 and train protocols accept all three of their candidates, and all six gain on Y (+0.5 to +2.0\pp{}). The f1 protocol shows the opposite case: its candidates had the highest confirm scores of all (+2.75 to +2.90\pp{}), but none passed the accept test (gains of +0.71 to +0.99\pp{} against a standard error of 1.01), and on Y they gained least (+0.36 to +0.95\pp{}). This is the expected pattern when the screen and confirm scores are inflated by a favourable sample: the accept stage, being independent, correctly rejects them. For all nine candidates, the sign of the accept gain on X matched the sign of the measured gain on Y.

\begin{table}[H]
\centering
\caption{Bielik-Minitron-7B: selected duplicated models. Confirm and accept are on X, measure on Y; Δ vs baseline in pp.}
\label{tab:b7_sel}
\resizebox{\textwidth}{!}{%
\begin{tabular}{lcccccccc}
\toprule
Protocol & Rank & Block & Depth & Confirm Δ (X) & Accept Δ (X) & Accepted & Measure Δ (Y) & Measure Δ excl.\ CBD (Y) \\
\midrule
f0    & 1 & 29–32 & 44 & +0.85 & +1.33 ± 0.98 & yes & +1.96 ± 0.78 & +1.34 ± 0.80 \\
f0    & 2 & 24–27 & 44 & +0.55 & +1.18 ± 0.98 & yes & +1.75 ± 0.77 & +1.51 ± 0.80 \\
f0    & 3 & 25–27 & 43 & +0.40 & +1.02 ± 0.98 & yes & +1.33 ± 0.77 & +1.18 ± 0.80 \\
\midrule
f1    & 1 & 22–23 & 42 & +2.90 & +0.71 ± 1.01 & no  & +0.36 ± 0.77 & −0.29 ± 0.80 \\
f1    & 2 & 31–32 & 42 & +2.85 & +0.99 ± 1.01 & no  & +0.95 ± 0.77 & +0.91 ± 0.80 \\
f1    & 3 & 32    & 41 & +2.75 & +0.81 ± 1.01 & no  & +0.38 ± 0.77 & +0.39 ± 0.80 \\
\midrule
train & 1 & 24–27 & 44 & +1.65 & +2.21 ± 0.38 & yes & +1.40 ± 0.55 & +1.15 ± 0.57 \\
train & 2 & 21–24 & 44 & +1.55 & +1.00 ± 0.45 & yes & +0.49 ± 0.55 & −0.04 ± 0.57 \\
train & 3 & 22–24 & 43 & +1.35 & +1.74 ± 0.42 & yes & +1.04 ± 0.55 & +0.69 ± 0.56 \\
\midrule
f0 + f1 pooled & 1 & 29–32 / 22–23 & & & & & +1.16 ± 0.55 & +0.52 ± 0.57 \\
\bottomrule
\end{tabular}}
\end{table}

The pooled row takes each fold's dup \#1. Since these are two different blocks (29–32 for f0, 22–23 for f1), it estimates the gain of the selection procedure rather than of one model; its task-balanced gain is +1.69\pp{} (+0.82\pp{} without CBD). The pooled row also ignores the outcome of the accept test. If f1 instead follows its accept test and keeps the baseline, its half contributes a gain of exactly zero, and the two-fold gain becomes the average of +1.96\pp{} (f0) and 0, that is $+0.98 \pm 0.39$\pp{}. This is the more faithful estimate of what the full procedure, including the accept test, delivers.

\subsection{Pruning on top}

The pruning criterion removed nothing from 7B. No cut passed the accept test on the baseline or on any duplicated model, in any protocol. The span with the smallest angular distance, layer 24, cost 4.6\pp{} on its own on f0's screen sample, and the two- and three-layer cuts cost 10–41\pp{}. The pruned picks are therefore the unpruned duplicated models: two-fold $+1.17 \pm 0.55$\pp{} and train-selected $+1.40 \pm 0.55$\pp{} (Table~\ref{tab:summary_prune}). The two-fold value differs slightly from the duplication summary ($+1.16$\pp{}) because the pruned pick of each fold is not necessarily its dup \#1. That the model tolerates no cut is consistent with its origin: Bielik-Minitron-7B was already compressed from Bielik-11B by structured pruning and distillation \cite{kinas2026minitron}, which plausibly removed the redundancy that the criterion would otherwise find.

\section{Bielik-11B (50 layers)}
\label{sec:b11}

\subsection{Duplication grid, all tasks pooled}

\begin{figure}[H]
    \centering
    \begin{subfigure}{0.8\textwidth}
        \centering
        \includegraphics[width=\textwidth]{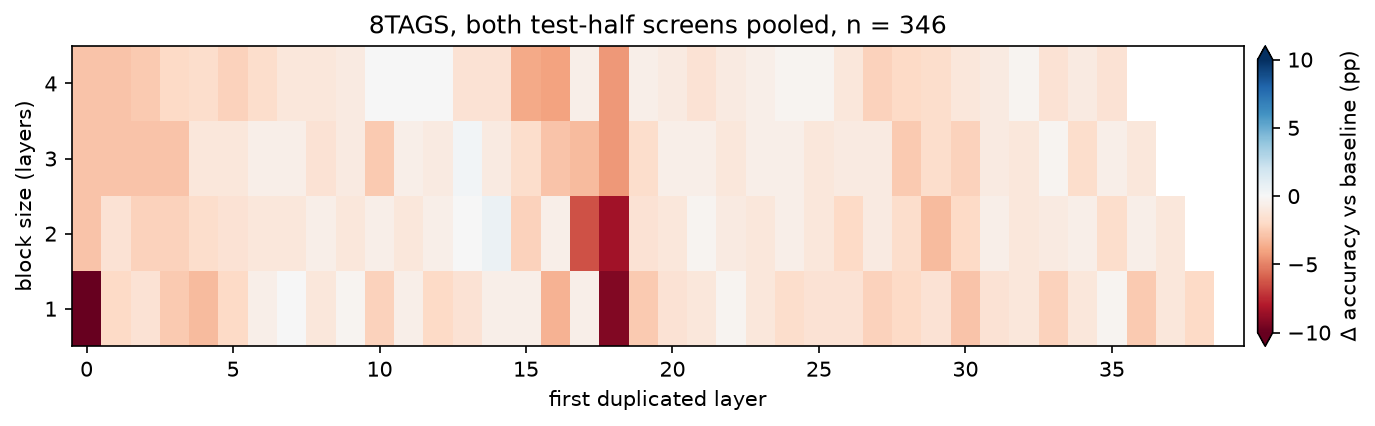}
        \caption{Screened on test half B (fold f0)}
    \end{subfigure}

    \begin{subfigure}{0.8\textwidth}
        \centering
        \includegraphics[width=\textwidth]{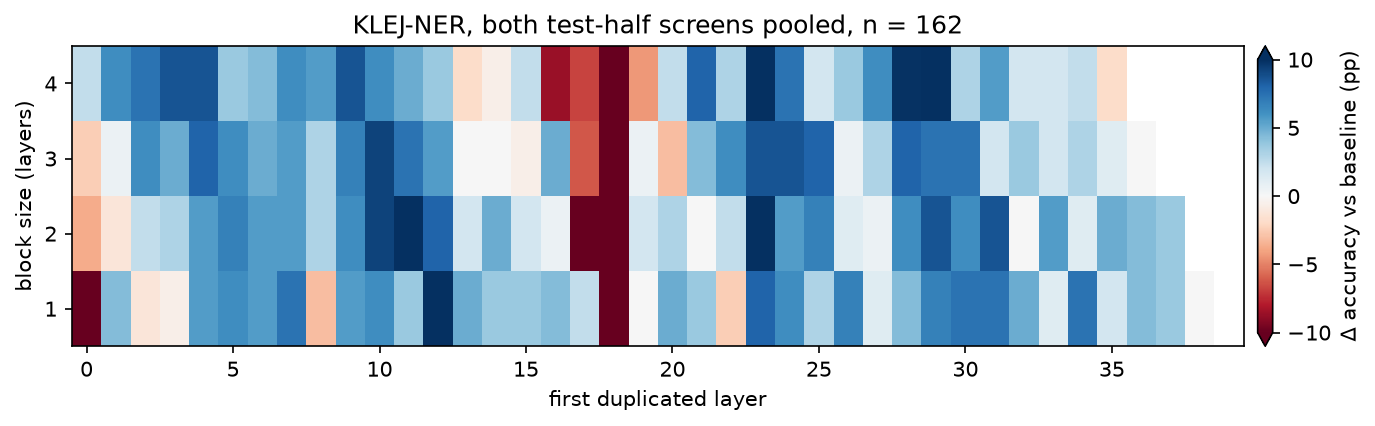}
        \caption{Screened on test half A (fold f1)}
    \end{subfigure}

    \begin{subfigure}{0.8\textwidth}
        \centering
        \includegraphics[width=\textwidth]{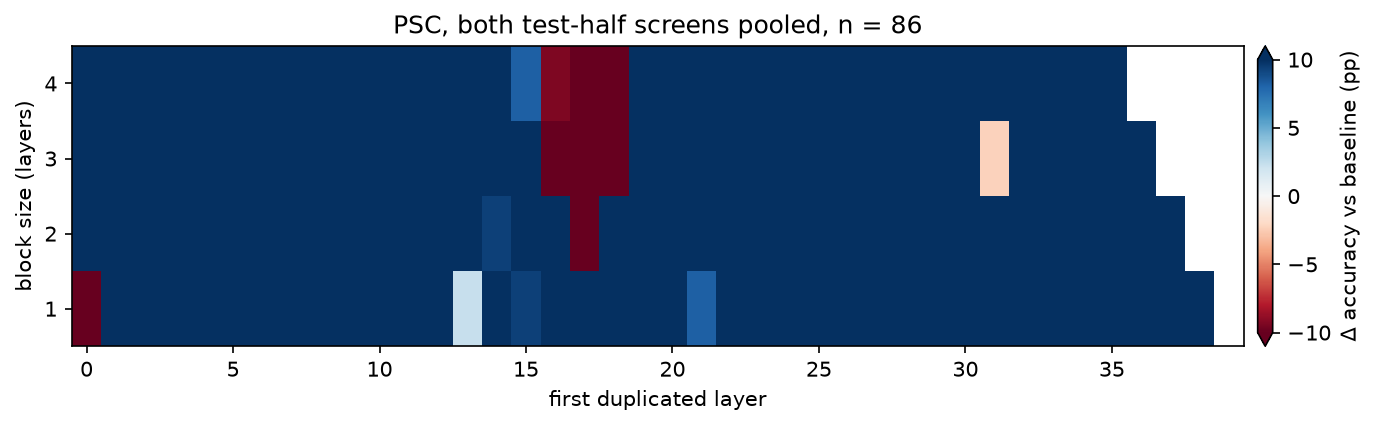}
        \caption{Screened on the train splits}
    \end{subfigure}
    \caption{Bielik-11B: all 190 duplications, screen Δ vs baseline (pp).}
    \label{fig:b11_grid}
\end{figure}

No region of 11B stands out (Figure~\ref{fig:b11_grid}). The best block per size lies in layers 28–32 on f0, 9–17 on f1, and 7–11 or 23 on train, and the largest screen gain is +4.2\pp{}, on f1 (Table~\ref{tab:b11_best}). The damaging configurations, by contrast, are consistent: every block that contains layer 24 loses at least 10.7\pp{} (layer 24 alone: −19 to −23\pp{}), and layer 0 loses the most (−36 to −42\pp{}).

\begin{table}[H]
\centering
\caption{Bielik-11B: best block per size on each selection sample (screen Δ vs baseline, pp).}
\label{tab:b11_best}
\begin{tabular}{llll}
\toprule
Block size & f0 screen (test half B) & f1 screen (test half A) & train screen \\
\midrule
1 & layer 29: +1.0 & layer 10: +4.2 & layer 23: +2.8 \\
2 & 29–30: +1.4 & 16–17: +4.0 & 9–10: +1.8 \\
3 & 28–30: +0.8 & 9–11: +3.8 & 7–9: +1.4 \\
4 & 29–32: +0.6 & 12–15: +3.8 & 8–11: +1.8 \\
worst (any size) & layer 0: −42.1 & layer 0: −36.4 & layer 0: −37.7 \\
configs above baseline & 9 / 190 & 150 / 190 & 36 / 190 \\
\bottomrule
\end{tabular}
\end{table}

The grids barely agree: Spearman ρ = 0.35 (f0 vs f1), 0.39 (f0 vs train) and 0.55 (f1 vs train), with 0, 2 and 2 of the top 10 shared. Whatever agreement there is comes from the blocks containing layer 24 or layer 0, which lose on every sample; among the configurations near zero, the order is mostly noise. The f1 grid again sits highest (baseline screen score 0.664, against 0.712 and 0.695), with 150 of 190 configurations above baseline against 9 on f0. Taken together, the grids show that 11B has a few layers that must not be repeated but no block whose repetition reliably helps: the differences between the best candidates are smaller than the noise of a 500-item screen.

\subsection{Duplication grid per evaluation dataset}

\begin{figure}[H]
    \centering
    \begin{subfigure}{0.49\textwidth}\centering\includegraphics[width=\textwidth]{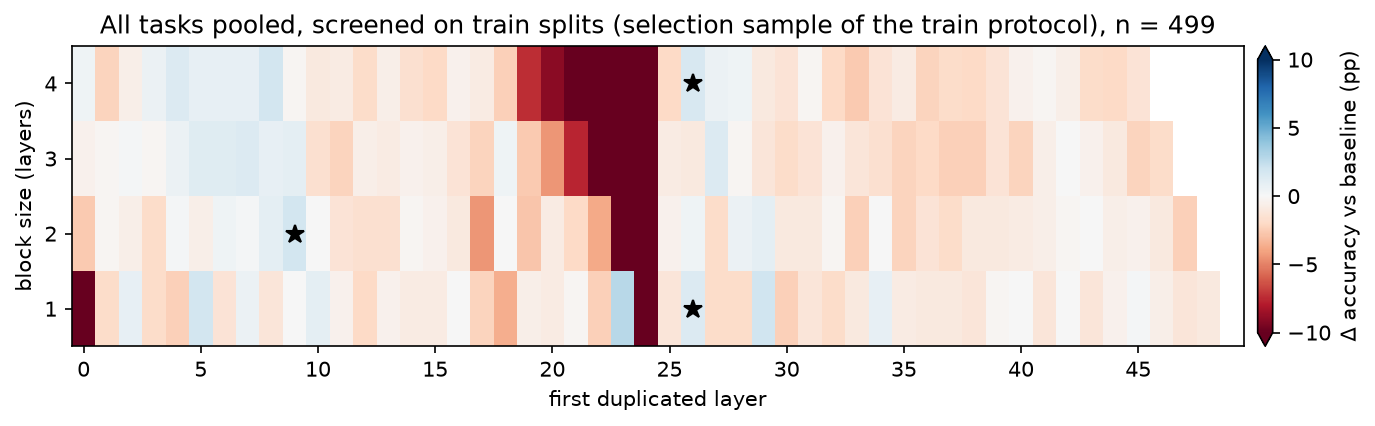}\caption{8TAGS ($n_{\mbox{screen}}=346$)}\end{subfigure}\hfill
    \begin{subfigure}{0.49\textwidth}\centering\includegraphics[width=\textwidth]{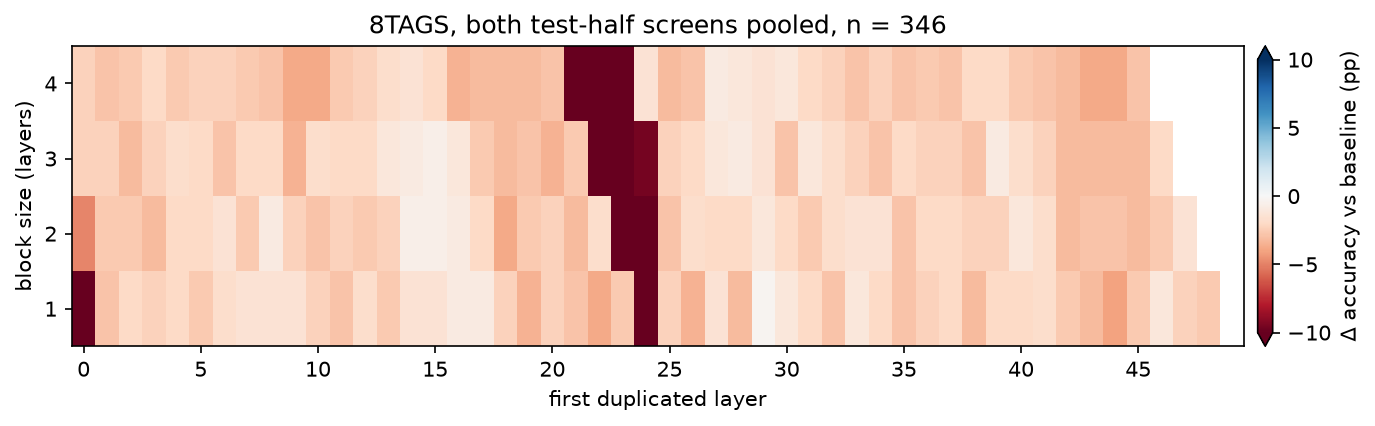}\caption{KLEJ-NER ($n_{\mbox{screen}}=162$)}\end{subfigure}

    \begin{subfigure}{0.49\textwidth}\centering\includegraphics[width=\textwidth]{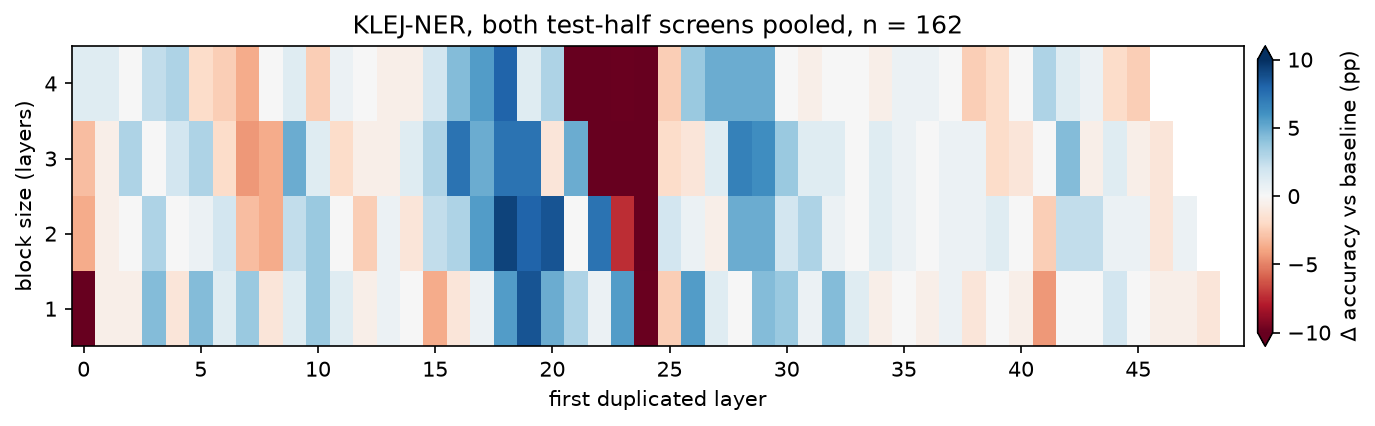}\caption{PSC ($n_{\mbox{screen}}=86$)}\end{subfigure}\hfill
    \begin{subfigure}{0.49\textwidth}\centering\includegraphics[width=\textwidth]{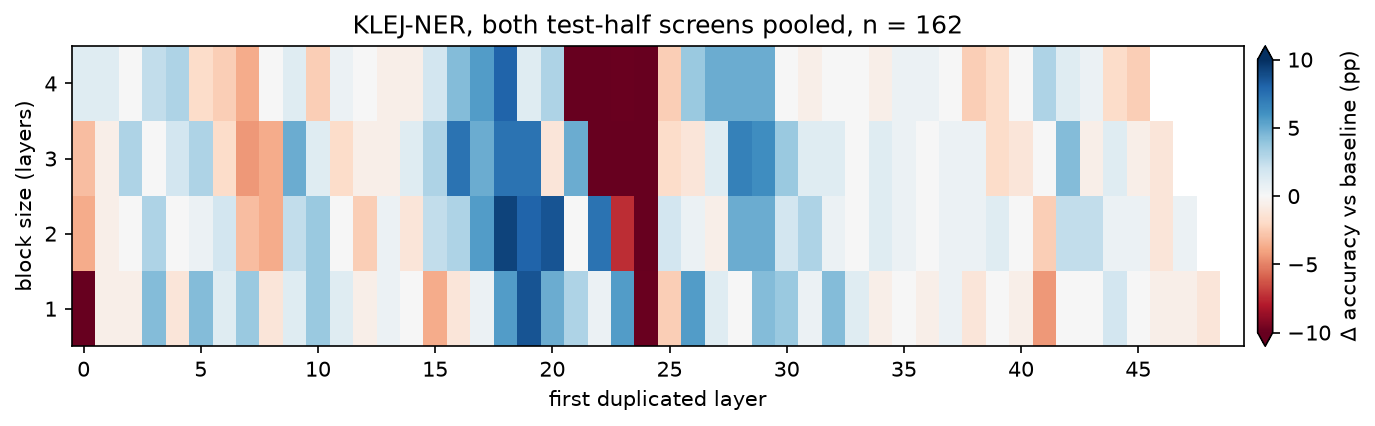}\caption{DYK ($n_{\mbox{screen}}=82$)}\end{subfigure}

    \begin{subfigure}{0.49\textwidth}\centering\includegraphics[width=\textwidth]{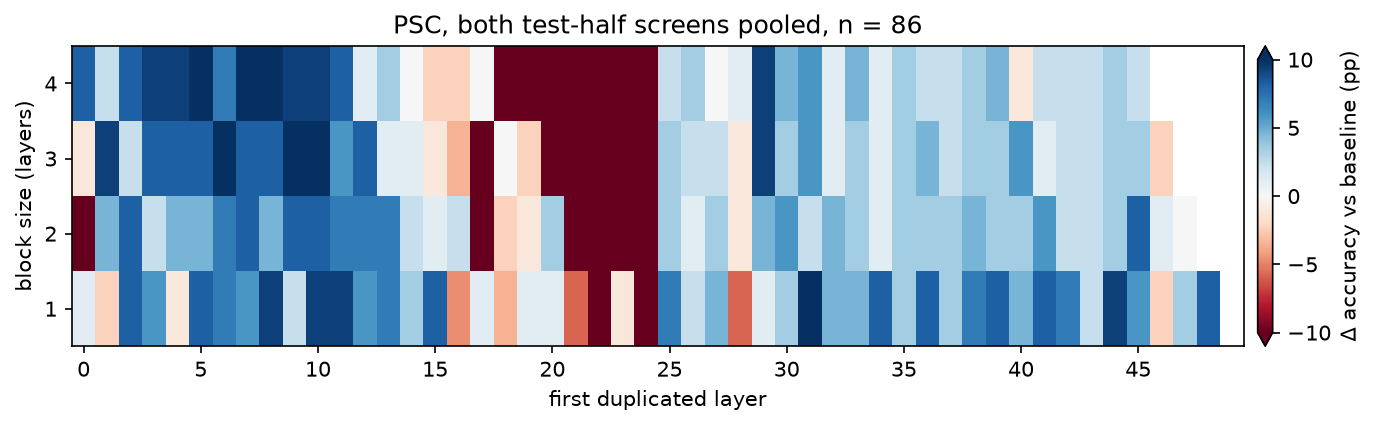}\caption{CBD ($n_{\mbox{screen}}=80$)}\end{subfigure}\hfill
    \begin{subfigure}{0.49\textwidth}\centering\includegraphics[width=\textwidth]{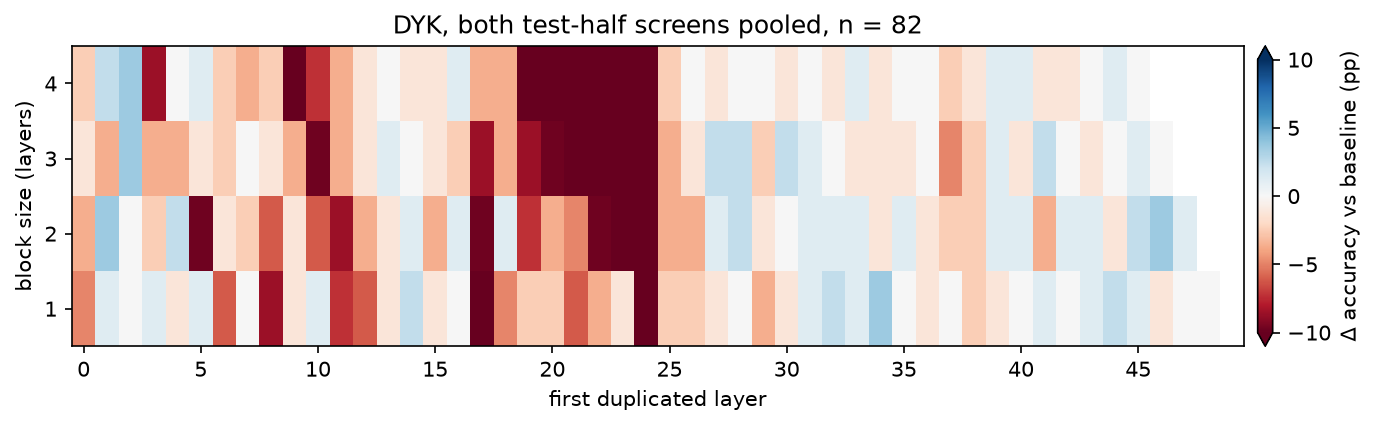}\caption{PPC ($n_{\mbox{screen}}=80$)}\end{subfigure}

    \begin{subfigure}{0.49\textwidth}\centering\includegraphics[width=\textwidth]{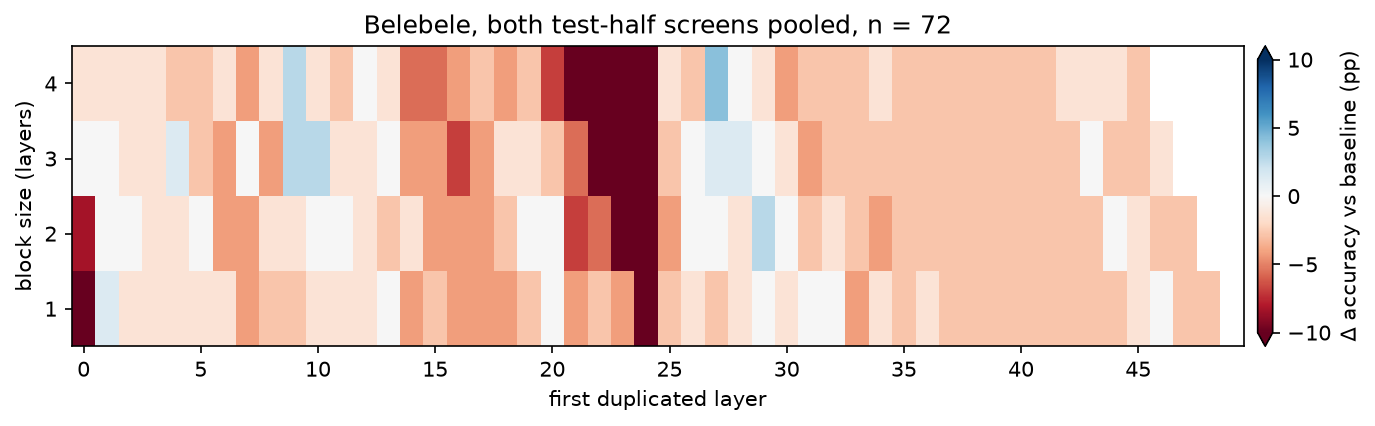}\caption{Belebele ($n_{\mbox{screen}}=72$)}\end{subfigure}\hfill
    \begin{subfigure}{0.49\textwidth}\centering\includegraphics[width=\textwidth]{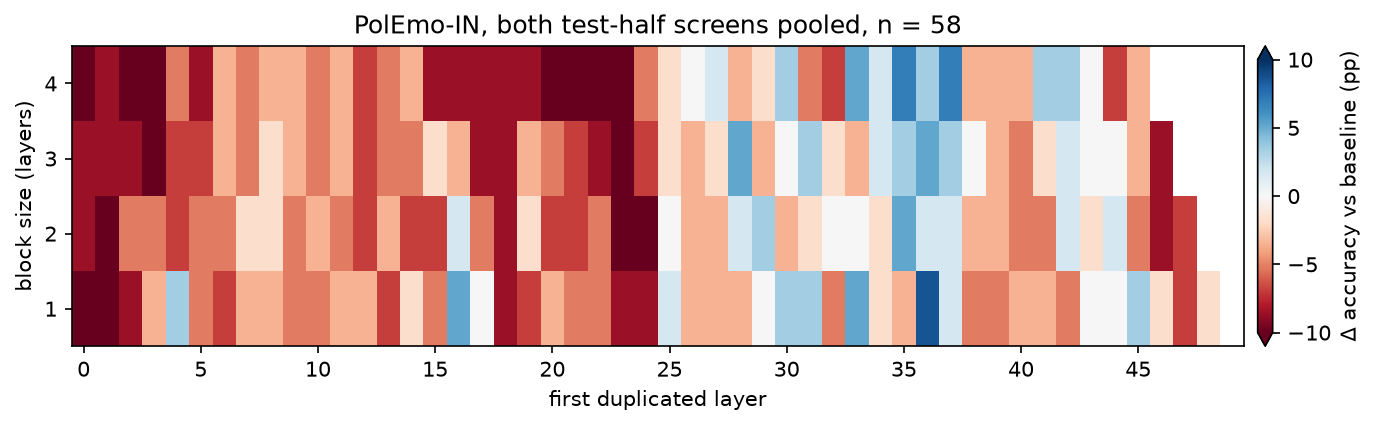}\caption{PolEmo-IN ($n_{\mbox{screen}}=58$)}\end{subfigure}

    \begin{subfigure}{0.49\textwidth}\centering\includegraphics[width=\textwidth]{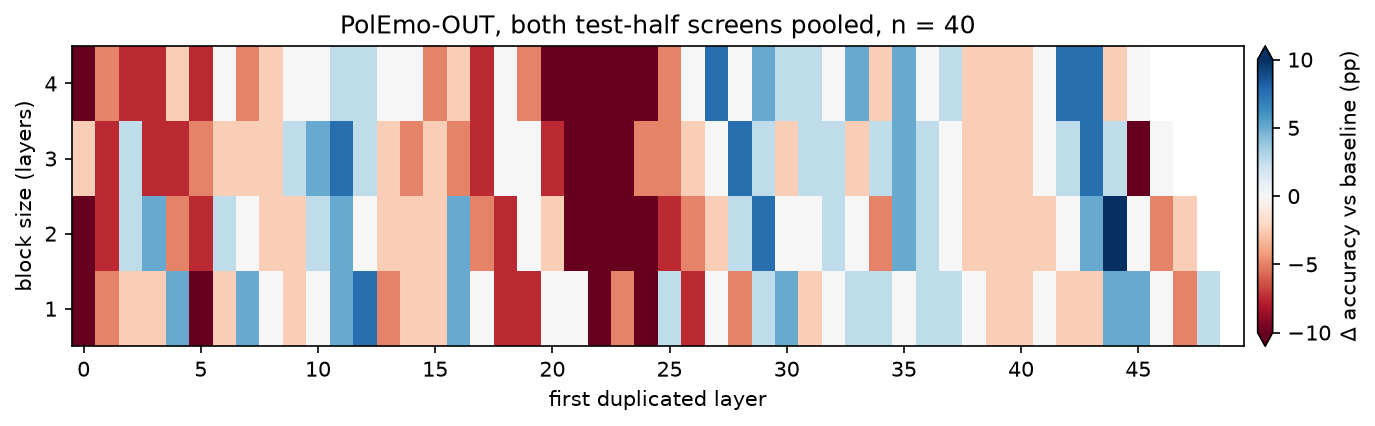}\caption{PolEmo-OUT ($n_{\mbox{screen}}=40$)}\end{subfigure}
    \caption{Bielik-11B: duplication grid per task, pooled test-half screens (1,000 items). Same colour scale as Figure~\ref{fig:b45_grid}.}
    \label{fig:b11_tasks}
\end{figure}

Duplication moves single tasks a lot, in both directions, and the moves cancel (Figure~\ref{fig:b11_tasks}, Table~\ref{tab:b11_tasks}). The train-selected model, with layer 26 duplicated, gains on CBD (+11.8\pp{}), PPC and KLEJ-NER (+4.5 to +4.6\pp{}), and loses on PolEmo-OUT (−8.5\pp{}) and PSC (−4.7\pp{}). On 8TAGS no configuration helps (0 of 190).

\begin{table}[H]
\centering
\caption{Bielik-11B per task. The last two columns are measured on the full test set for the train-selected model (layer 26 duplicated) and the train-selected pruned pick (layers 20–23 removed, no duplication).}
\label{tab:b11_tasks}
\resizebox{\textwidth}{!}{%
\begin{tabular}{lccccccc}
\toprule
\textbf{Task} & \makecell{\textbf{Screen}\\$\mathbf{n}$} & \makecell{\textbf{Baseline}\\\textbf{acc.}} & \makecell{\textbf{Best block on}\\\textbf{screen (Δ)}} & \makecell{\textbf{Layer 26 on}\\\textbf{screen Δ}} & \makecell{\textbf{Configs above}\\\textbf{baseline}} & \makecell{\textbf{Layer 26 measured}\\\textbf{Δ (Y)}} & \makecell{\textbf{Pruned pick}\\\textbf{measured Δ (Y)}} \\
\midrule
8TAGS      & 346 & 0.777 & 29 (−0.3)     & −3.5  & 0 / 190   & −0.9 ± 0.9  & −0.9 ± 0.9 \\
KLEJ-NER   & 162 & 0.358 & 18–19 (+9.3)  & +5.6  & 99 / 190  & +4.5 ± 1.5  & −2.2 ± 1.5 \\
PSC        & 86  & 0.849 & 7–10 (+12.8)  & +2.3  & 144 / 190 & −4.7 ± 1.6  & −13.8 ± 1.7 \\
DYK        & 82  & 0.829 & 34 (+3.7)     & −2.4  & 48 / 190  & −0.2 ± 1.7  & +2.0 ± 1.6 \\
CBD        & 80  & 0.338 & 22–25 (+43.8) & +21.2 & 151 / 190 & +11.8 ± 2.2 & +20.8 ± 2.2 \\
PPC        & 80  & 0.700 & 0–2 (+13.8)   & +5.0  & 105 / 190 & +4.6 ± 2.0  & +4.9 ± 2.1 \\
Belebele   & 72  & 0.875 & 27–30 (+4.2)  & −1.4  & 9 / 190   & −2.0 ± 1.6  & −0.9 ± 1.6 \\
PolEmo-IN  & 58  & 0.776 & 36 (+8.6)     & −3.4  & 33 / 190  & −0.7 ± 2.1  & −2.8 ± 2.1 \\
PolEmo-OUT & 40  & 0.825 & 44–45 (+10.0) & −7.5  & 54 / 190  & −8.5 ± 2.8  & −5.1 ± 2.8 \\
\bottomrule
\end{tabular}}
\end{table}

The per-task optima also conflict with each other. CBD's best block on screen, 22–25 (+43.8\pp{} on CBD), contains layer 24, and on all tasks pooled it loses 27–33\pp{}. A configuration that is excellent for one task can thus be among the worst for the model as a whole.

\subsection{Selected blocks: X versus Y}

The three protocols select three different regions (around layer 28 for f0, layers 9–11 for f1 and layers 26–29 or 9–10 for train), and no measured gain exceeds 1.3\pp{}; only train's dup \#2 (9–10, $+1.29 \pm 0.53$\pp{}) clears two standard errors (Table~\ref{tab:b11_sel}). The accept test also predicts Y poorly here: f0 rejects blocks that do gain on Y, and f1 accepts blocks that gain much less on Y than on the accept sample (+0.60 to +0.95\pp{} against +1.39 to +2.12\pp{}). Across the 21 distinct edited models in Tables~\ref{tab:b11_sel} and~\ref{tab:b11_prune}, the sign on X matched the sign on Y in only 11, which is about what one expects from coin flips. At this scale, the true effect of most candidate edits is close to zero, and the selection noise is of the same order.

\begin{table}[H]
\centering
\caption{Bielik-11B: selected duplicated models. Confirm and accept are on X, measure on Y; Δ vs baseline in pp.}
\label{tab:b11_sel}
\resizebox{\textwidth}{!}{%
\begin{tabular}{lcccccccc}
\toprule
Protocol & Rank & Block & Depth & Confirm Δ (X) & Accept Δ (X) & Accepted & Measure Δ (Y) & Measure Δ excl.\ CBD (Y) \\
\midrule
f0    & 1 & 27–29 & 53 & +1.10 & −0.21 ± 0.94 & no  & +0.77 ± 0.74 & +0.77 ± 0.76 \\
f0    & 2 & 29    & 51 & +0.60 & −0.13 ± 0.95 & no  & +0.70 ± 0.74 & +0.33 ± 0.76 \\
f0    & 3 & 29–32 & 54 & +0.60 & −0.26 ± 0.94 & no  & −0.13 ± 0.74 & +0.67 ± 0.76 \\
\midrule
f1    & 1 & 9–10  & 52 & +0.45 & +2.12 ± 0.96 & yes & +0.87 ± 0.74 & +0.72 ± 0.76 \\
f1    & 2 & 9–11  & 53 & +0.45 & +1.75 ± 0.97 & yes & +0.60 ± 0.74 & +0.46 ± 0.76 \\
f1    & 3 & 10    & 51 & +0.40 & +1.39 ± 0.96 & yes & +0.95 ± 0.74 & +1.06 ± 0.75 \\
\midrule
train & 1 & 26    & 51 & +2.00 & +1.34 ± 0.43 & yes & +0.78 ± 0.53 & −0.16 ± 0.55 \\
train & 2 & 9–10  & 52 & +1.80 & +0.97 ± 0.44 & yes & +1.29 ± 0.53 & +1.07 ± 0.54 \\
train & 3 & 26–29 & 54 & +1.70 & +0.55 ± 0.38 & yes & +0.71 ± 0.52 & +0.80 ± 0.54 \\
\midrule
f0 + f1 pooled & 1 & 27–29 / 9–10 & & & & & +0.82 ± 0.52 & +0.75 ± 0.54 \\
\bottomrule
\end{tabular}}
\end{table}

The pooled row takes each fold's dup \#1; its task-balanced gain is +0.82\pp{} (+0.70\pp{} without CBD). If f0 follows its accept test and keeps the baseline, its half contributes zero and the two-fold gain becomes the average of 0 and +0.87\pp{} (f1), that is $+0.43 \pm 0.37$\pp{}, which is not distinguishable from zero. Interestingly, the protocol that rejected its candidates (f0) would have gained about as much on Y as the one that accepted them (f1). For 11B, therefore, neither the choice of block nor the decision to duplicate at all can be made reliably with samples of this size.

\subsection{Pruning on top}

The pruning criterion can remove three to six layers of 11B at no pooled cost (Table~\ref{tab:b11_prune}), but the cost moves between tasks. On the baseline, the accepted cut is layers 20–23 (train), 21–23 (f1), or 20–23 together with 40–41 (f0); these are the spans with the smallest angular distance. Notably, they sit immediately before layer 24, whose duplication is the most harmful middle-layer edit.

\begin{table}[H]
\centering
\caption{Bielik-11B: pruned models, Δ vs baseline in pp, measured on Y.}
\label{tab:b11_prune}
\resizebox{\textwidth}{!}{%
\begin{tabular}{lccccc}
\toprule
Model & \makecell{Depth\\f0 / f1 / train} & \makecell{f0 + f1\\pooled Δ} & \makecell{pooled Δ\\excl.\ CBD} & \makecell{train-selected\\Δ} & \makecell{train-selected\\Δ excl.\ CBD} \\
\midrule
dup \#1, not pruned  & 53 / 52 / 51 & +0.82 ± 0.52 & +0.75 ± 0.54 & +0.78 ± 0.53 & −0.16 ± 0.55 \\
pruned dup \#1   & 49 / 49 / 47 & +0.42 ± 0.53 & −0.41 ± 0.54 & −0.65 ± 0.54 & −2.56 ± 0.55 \\
pruned dup \#2   & 45 / 47 / 46 & +0.06 ± 0.53 & −1.67 ± 0.54 & −0.58 ± 0.54 & −1.93 ± 0.55 \\
pruned dup \#3   & 52 / 47 / 52 & −0.12 ± 0.53 & −0.26 ± 0.54 & +0.81 ± 0.52 & +1.01 ± 0.54 \\
pruned baseline  & 44 / 47 / 46 & −0.18 ± 0.53 & −1.28 ± 0.54 & −0.07 ± 0.53 & −1.86 ± 0.55 \\
\textbf{pruned pick} & 45 / 47 / 46 & −0.02 ± 0.53 & −1.18 ± 0.54 & −0.07 ± 0.53 & −1.86 ± 0.55 \\
\bottomrule
\end{tabular}}
\end{table}

The per-task picture (Table~\ref{tab:b11_tasks}, last column) explains why the pooled cost is near zero. Removing layers 20–23 raises CBD by +20.8\pp{} and PPC by +4.9\pp{}, and slightly improves DYK (+2.0\pp{}). It lowers PSC by −13.8\pp{}, PolEmo-OUT by −5.1\pp{}, PolEmo-IN by −2.8\pp{} and KLEJ-NER by −2.2\pp{}, while 8TAGS and Belebele change by less than one standard error. The large CBD gain offsets the losses elsewhere; without CBD, the pruned pick loses 1.2–1.9\pp{}. PSC is the task most damaged by pruning in both 4.5B and 11B, which suggests that summary verification depends on layers that the angular-distance criterion judges redundant on generic text.

Because these edits require no training, nothing forces one depth configuration to serve every task. A model could keep several depth variants, sharing the same weights, and choose among them per task or per request. For 11B, for example, a variant without layers 20–23 could serve harmful-content detection and paraphrase tasks, while the full model serves summary verification and sentiment. Making such a choice reliably would require larger selection samples per task than we used here, and we leave it to future work.

On the duplicated models, the criterion removed the same span (layers 20–23 or part of it, sometimes with 40–41) and kept the duplicated block. One combination stands out: pruned train dup \#3, with layers 22–23 removed and 26–29 duplicated (52 layers in total), is the only train-selected pruned model whose gain remains positive without CBD ($+1.01 \pm 0.54$\pp{}, overall $+0.81 \pm 0.52$\pp{}). It removes layers just before the critical layer 24 and repeats layers just after it. Its gain is below two standard errors, and it is one of many candidates measured on Y, so it should be read as a hypothesis for further study rather than as a result.

\section{Discussion and limitations}
\label{sec:discussion}

\paragraph{Depth sensitivity decreases with scale.} The three models line up in a clear order. The smallest model gains several points from a repeated late block, the 7B model gains about one point, and the 11B model gains nothing measurable. Pruning shows the mirror image: only the 11B model has layers that can be removed. One reading is that the smaller models are capacity-limited, so an extra pass through a late block, where task-relevant features are refined, adds useful computation; the 11B model has spare depth, which makes both extra and missing layers matter less. Model history may also play a role. Bielik-Minitron-7B was already compressed by pruning \cite{kinas2026minitron}, which is consistent with it having no removable layers. Bielik-11B was built by depth up-scaling, which duplicates layers of a base model before further training \cite{ociepa2025bielik11b}, and this could leave redundant layers in its middle. Bielik-4.5B was also built by depth up-scaling \cite{ociepa2025bielikv3small}, however, and shows no such redundancy, so this explanation is at most partial. With three models, we cannot separate the effect of size from that of training history.

\paragraph{CBD swings the totals.} In 4.5B, CBD contributes 3.2 of the 5.6\pp{} gain. The gain is not simply a shift towards the majority label (81\% \emph{nieszkodliwa}, harmless): with 52–54 duplicated, accuracy rises from 0.38 to 0.82 on harmless items and from 0.33–0.41 to 0.70–1.00 on each harmful class. In 11B, removing layers 20–23 adds +20.8\pp{} on CBD alone. Since all three baselines score far below the majority-class rate, we believe the instruction-tuned models are poorly calibrated on this zero-shot prompt, and that the depth edits mainly fix the answer choice on a task the models already partly understand, rather than adding new knowledge. Whatever the mechanism, a single small task with an unusual baseline can decide whether an edit counts as an improvement. This is why every headline number is given with and without CBD, and why we consider the excl.-CBD numbers the more conservative summary.

\paragraph{Selection is the bottleneck at scale.} For 4.5B, all three protocols agree and every candidate improves on Y. For 11B, the sign of the accept gain predicts the sign on Y no better than chance. When the true effects are within $\pm 1$\pp{}, a 500-item screen and a 3,800-item accept sample are too small to rank candidates, and the screen grid mostly reflects noise and the properties of the sample.

\paragraph{The f1 screen sample favours change.} Its baseline score is the lowest of the three screens in every model (0.632, 0.672 and 0.664), and its grid has the most configurations above baseline (118/230, 127/150, 150/190). Part of the baseline's error on this sample is chance, and an edited model, whose errors are only partly correlated with the baseline's, tends to make fewer of the same errors. Selection on f1 is therefore optimistic. In 7B the accept test correctly rejected f1's blocks; in 11B it accepted them, and they gained less on Y than on X.

\paragraph{Limitations.}
\begin{itemize}
\item \textbf{Zero-shot multiple choice only.} Generation quality, few-shot use and long-context tasks were not measured; duplicated or pruned models may behave differently on them.
\item \textbf{One run per protocol}, with one split and one seed. The train splits may have been seen during instruction tuning.
\item \textbf{Block sizes stop at 4.} For 4.5B the best region (51–54) sits at this edge, so longer blocks ending at layer 54 are worth evaluating.
\item \textbf{No healing.} Pruned models were not fine-tuned after the cut, unlike in \cite{gromov2024unreasonable}; a short healing step may recover part of the loss.
\item \textbf{Three models.} Size and training history are confounded, as discussed above.
\end{itemize}

\section{Reproducibility}
\label{sec:repro}

Table~\ref{tab:repro} lists where the code and data behind every number are stored. Settings: screen 500 items, confirm 2,000, accept the rest of X; ten finalists after the screen, top three passed to pruning; pruning span lengths 1–3 with three candidate cuts each; $64 \times 2{,}048$ tokens of Polish C4 for the angular-distance profile. The batch size was 64 for 4.5B and 7B and 32 for 11B. Three 11B train-protocol configurations, first scored on CPU after a GPU fault, were deleted from the cache and rescored on the GPU.

\begin{table}[H]
\centering
\small
\caption{Location of code and data.}
\label{tab:repro}
\begin{tabular}{lp{9cm}}
\toprule
What & Where \\
\midrule
Pipeline                     & \texttt{src/exhaustive\_polish.py} \\
Launcher and job queue       & \texttt{scripts/run\_exh\_polish.sh}, \texttt{scripts/exh\_queue.sh} \\
Train-split task definitions & \texttt{src/pl\_tasks\_train/} \\
Tables and heatmaps          & \texttt{src/make\_exh\_polish\_report.py} (fixed ±10\pp{} scale, \texttt{RdBu}) \\
Every number above           & \texttt{data/exh\_pl\_\{bielik-45b, bielik-minitron-7b, bielik-11b\}-v30-instruct\_report.json} \\
Per-item scores              & \texttt{results/exh\_pl\_cache\_<model>\_\{f0,f1,train\}.db} \\
Markdown copy of this report & \texttt{docs/exh-polish/bielik.md} \\
\bottomrule
\end{tabular}
\end{table}

\section{Conclusion}
\label{sec:conclusion}

We searched all blocks of one to four layers for duplication, and applied angular-distance pruning, in three Polish Bielik models, separating the samples used to select an edit from those used to measure it. Weight-free depth edits behave very differently across scales. In Bielik-4.5B, repeating layers 52–54 is a robust, training-free improvement of $+5.6$\pp{} ($+2.5$\pp{} without CBD), chosen identically by every protocol. In Bielik-Minitron-7B, duplication still helps by about one point, but the best block depends on the sample. In Bielik-11B, duplication brings no measurable gain, while layers 20–23 can be removed at no pooled cost, though with large shifts between tasks. Throughout, a single benchmark (CBD) can turn a loss into a gain, so per-task reporting is essential.

For practitioners, duplication of a late block is a cheap way to improve a small model without training, provided the choice is validated on held-out data. For larger models, the per-task results suggest that depth could be adapted to the task rather than fixed: since all variants share the same weights, a model could switch between them at inference time. Future work includes longer blocks, generation and few-shot tasks, a healing step after pruning, larger selection samples, and models of other sizes and training histories to separate the effects of scale and construction.

\bibliographystyle{unsrt}
\bibliography{references}

\end{document}